\documentclass{article}

\PassOptionsToPackage{numbers,compress}{natbib}
\usepackage[preprint]{neurips_2026}
\usepackage{placeins}

\usepackage[utf8]{inputenc}
\usepackage[T1]{fontenc}
\usepackage{hyperref}
\usepackage{url}
\usepackage{booktabs}
\usepackage{graphicx}
\usepackage{amsfonts}
\usepackage{nicefrac}
\usepackage{microtype}
\usepackage{xcolor}
\usepackage{amsmath}
\usepackage{amssymb}
\usepackage{makecell}
\usepackage{multirow}
\usepackage{capt-of}
\usepackage{wrapfig}
\usepackage{algorithm}
\usepackage{algpseudocode}
\usepackage{needspace}
\usepackage{tabularx}
\usepackage{array}

\title{Mixture-of-Hierarchical Experts: Optimized Mamba Architecture for Vision Diffusion}

\author{%
  Yejun Jung$^{1}$ \qquad Dongyun Kim$^{2}$ \qquad Jinsun Park$^{1,3}$\thanks{Corresponding author.} \\
  $^{1}$ School of Computer Science and Engineering \\
  $^{2}$ Department of Information Convergence Engineering \\
  $^{3}$ Digital-X AIoT Research Center \\
  Pusan National University, Busan, Republic of Korea \\
  \texttt{\{yejun2, dongyoon0201, jspark\}@pusan.ac.kr}
}

\begin{document}

\raggedbottom
\maketitle

\begin{abstract}
Existing Mamba-based diffusion backbones primarily rely on sequential propagation,
providing limited mechanisms for explicitly modeling spatial and multi-scale
representations.
We address this limitation by proposing \textbf{Mixture-of-Hierarchical Experts (MoH)},
a Mamba-based diffusion backbone that introduces hierarchical Mamba scanning
across multiple spatial resolutions.
This hierarchy allows Mamba to capture complementary representations ranging
from coarse global structure to fine-grained spatial details.
However, the representations and computations required for denoising vary
substantially across timesteps, making a fixed hierarchical computation
suboptimal.
Rather than using a fixed hierarchy, MoH organizes choices in representation
scale, feature transformation, and Mamba propagation depth into a structured
expert space.
These choices are dynamically coordinated according to the denoising state,
allowing both spatial representation and sequential processing to evolve
throughout denoising.
At comparable model scales, MoH substantially improves generation quality in both
unconditional and text-conditional settings, reducing FID from 14.27 to 7.99 on
CelebA-HQ $256\times256$ and from 41.80 to 20.00 on MS-COCO, while also reducing
GFLOPs and inference latency. Code will be available at https://github.com/yejun2/Mixture-of-Hierarchical-Experts.

\end{abstract}

\section{Introduction}
\label{sec:introduction}

Diffusion models have emerged as the dominant paradigm for image generation, achieving state-of-the-art performance across a wide range of vision tasks~\citep{ho2020denoising, dhariwal2021diffusion, rombach2022high, salimansprogressive, song2023consistency, zhang2023adding}.
Recent progress has been driven by advances in backbone architectures, with U-Net-based models~\citep{ronneberger2015u, rombach2022high, saharia2022image} providing strong multi-scale inductive biases~\citep{NEURIPS2021_20568692}, and Transformer-based models offering powerful global context modeling~\citep{peebles2023scalable, bao2023all, chen2023pixart, lu2024fit, gupta2024photorealistic, chen2024gentron, kolesnikov2022uvim, ma2024sit}.
However, these approaches suffer from fundamental computational inefficiency~\citep{choromanski2020rethinking, dao2022flashattention}. In particular, Transformer-based diffusion models rely on global self-attention with $\mathcal{O}(N^2)$ complexity, and in diffusion models, backbone computation is repeatedly applied across denoising steps, amplifying the overall computational cost.

\begin{figure}[t]
  \centering
  \includegraphics[width=\linewidth]{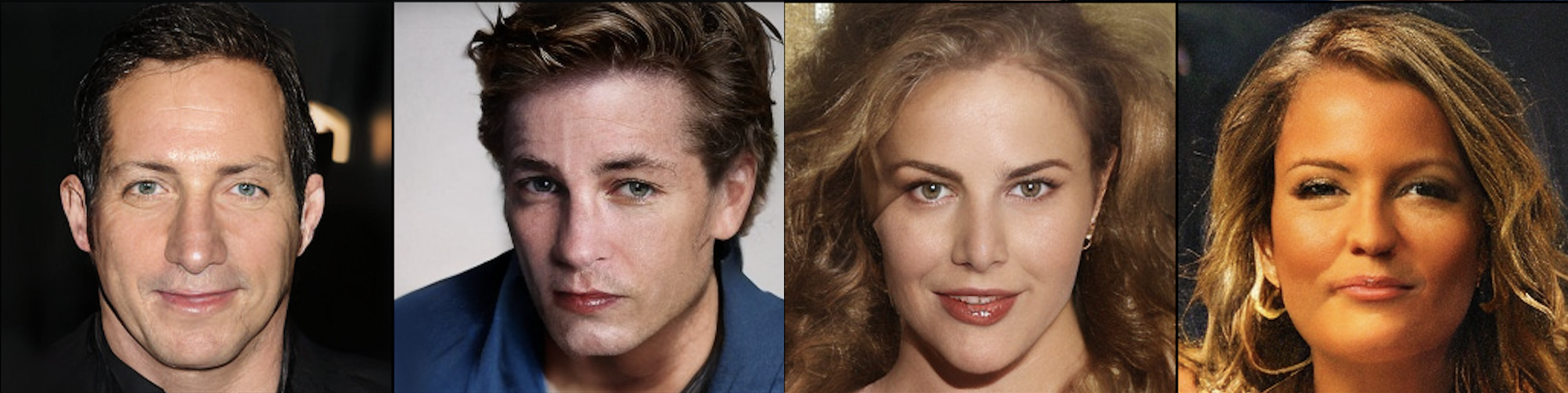}
  \caption{
    Samples generated by MoH-B on CelebA-HQ at 256 × 256 resolution.
    }

  \label{fig:qualitive_for_abstract}
\end{figure}

To address this challenge, recent work has explored linear-time architectures such as State Space Models (SSMs), notably Mamba~\citep{gu2023mamba}, which enables sequence modeling with $\mathcal{O}(N)$ complexity and offers a promising direction for scalable diffusion backbones.
However, directly applying Mamba to vision tasks remains challenging, as visual data is inherently two-dimensional, while Mamba operates through one-dimensional sequential propagation~\citep{zhu2024vision, liu2024vmamba, huang2024localmambavisualstatespace, gu2021efficiently, pei2025efficientvmamba, yang2024plainmamba}.
This mismatch limits its ability to effectively capture spatial topology and multi-scale features.

Existing approaches, such as ZigMa~\citep{hu2024zigma}, attempt to alleviate this issue through multi-directional or stochastic scanning strategies that improve spatial coverage.
However, these methods remain fundamentally sequential and primarily modify the traversal order, rather than explicitly modeling how spatial information should be structured and aggregated.
As a result, spatial features are still processed in a largely uniform manner, without a mechanism to adaptively integrate information across resolutions or spatial regions.

At the same time, diffusion models exhibit inherently timestep-dependent behavior.
At high-noise timesteps, effective denoising relies on capturing coarse global structures, whereas at low-noise timesteps, the model must refine fine-grained details~\citep{choi2022perception, balaji2022ediff}.
Despite this, existing Mamba-based approaches apply identical computations across timesteps, lacking an explicit mechanism to adapt representation, computation depth, and feature mixing to the evolving requirements of the denoising process.
Consequently, they often rely on uniformly deep architectures to handle all cases, leading to inefficient computation and suboptimal feature utilization.

In this work, we propose \textbf{Mixture-of-Hierarchical Experts (MoH)}
to address these limitations.
Unlike existing Mamba backbones that process visual tokens through sequential
scanning at a fixed resolution, MoH organizes Mamba scanning hierarchically
across multiple spatial resolutions, providing an explicit multi-scale spatial
inductive bias.
Rather than using this hierarchy as a fixed architecture, MoH formulates
the architectural choices arising from hierarchical scanning as a structured
expert space that can adapt to the current denoising state.
Specifically, MoH adapts the active representation scales, the degree of spatial
mixing before compression, and Mamba propagation depth.
The latter provides a complementary control over representation, as deeper
Mamba layers tend to form higher-level representations while shallower layers
retain more localized information~\citep{huang2025stochastic}.
An integrated routing controller coordinates these architectural decisions to
construct a computation path that evolves throughout denoising.

\paragraph{Contributions.}
\begin{itemize}
    \item We introduce a \textbf{hierarchical Mamba architecture} that performs Mamba scanning across multiple spatial resolutions, providing explicit multi-scale spatial structure for visual generation beyond flat sequential processing.

    \item Rather than using hierarchy as a fixed architecture, we formulate the \textbf{architectural choices arising from the hierarchy}---including representation scale, feature transformation, and Mamba propagation depth---as a structured expert space that can be adaptively selected throughout denoising.

    \item We introduce \textbf{coordinated routing} conditioned on denoising states,
 where SSR, CMR, and EDR jointly adapt active representation scales, spatial mixing
    and compression, and Mamba propagation depth to construct an appropriate
    computation path for each denoising state.

    \item MoH substantially improves generation quality on both CelebA-HQ and
    MS-COCO while reducing computational cost and inference latency. As shown in
    Fig.~\ref{fig:qualitive_for_abstract}, MoH also generates visually coherent samples with fine-grained details.
\end{itemize}

\section{Related Work}

\paragraph{Diffusion Backbones.}
Early diffusion models~\cite{ho2020denoising} adopted U-Net~\cite{ronneberger2015u} as the standard denoising backbone, and it has remained the dominant choice in much of the subsequent literature.
U-Net follows an encoder--decoder architecture that progressively compresses the input into hierarchical representations and reconstructs the output through a coarse-to-fine decoding process, with skip connections.
This design endows the network with a strong multi-scale inductive bias, while the skip connections directly propagate high-resolution information from the encoder to the decoder.
Such properties align naturally with the requirements of diffusion models, where the denoising network must repeatedly recover both global structure and local detail from noisy inputs at every timestep, making U-Net a particularly effective backbone for this task.

More recently, Transformer-based architectures~\cite{peebles2023scalable, bao2023all} have emerged as a competitive alternative and are now widely adopted in large-scale diffusion models~\cite{esser2024scaling}. 
Unlike U-Net backbones, these models discard the convolutional encoder--decoder hierarchy. Instead, the noisy latent is partitioned into non-overlapping patches, projected into tokens, and processed by a stack of homogeneous Transformer blocks. Timestep and conditioning information are injected via adaptive layer normalization.
This design enables global receptive fields from the first layer through self-attention and removes the architectural asymmetry between encoder and decoder. It also exhibits favorable scaling behavior, as performance improves predictably with model size, data, and compute.
These properties are particularly beneficial for diffusion models in high-dimensional latent spaces, where capturing long-range dependencies and scaling to large model sizes are critical. This explains the strong empirical performance of Transformer backbones in modern text-to-image systems.

More recently, State Space Models (SSMs), particularly Mamba~\cite{gu2023mamba}, have been adapted to 2D vision tasks~\cite{zhu2024vision, liu2024vmamba} and have been explored as efficient alternatives to attention-based backbones for diffusion~\cite{teng2024dim, yan2024diffusion, hu2024zigma}. 
Mamba treats the input as a one-dimensional sequence and propagates information through a selective state-space update, where transition and projection parameters are conditioned on the input. The full sequence is processed in linear time.
This design provides linear complexity in sequence length and introduces input-adaptive global memory, making it appealing for high-resolution latents whose token counts grow rapidly with image size.
However, existing Mamba-based diffusion models still fall short of Transformer-based counterparts in generation quality. The underlying 1D causal scan imposes an arbitrary ordering on inherently 2D latents, leading to a range of hand-designed scan strategies, including bidirectional~\cite{zhu2024vision}, cross-directional~\cite{liu2024vmamba}, and zigzag~\cite{hu2024zigma} scans. 
While these approaches improve spatial coverage, they introduce biases toward specific traversal patterns, with no superior strategy. The compressed recurrent state limits dense long-range interactions that self-attention captures more directly. As a result, designing competitive and scan-agnostic SSM-based diffusion backbones remains an open problem.

\paragraph{Adaptive Computation and Routing.}
A complementary line of research investigates adaptive computation~\cite{shazeer2017outrageously, graves2016adaptive, riquelme2021scaling, fedus2022switch}. 
This direction is motivated by the observation that not all inputs require the same amount of compute, and that conditionally activated subnetworks can improve the capacity--efficiency trade-off over uniformly dense models.
These methods introduce learned routing mechanisms that selectively activate a subset of parameters per input. 
For example, mixture-of-experts layers dispatch each token to a small number of expert sub-networks via a gating function, while dynamic-depth and early-exit models adjust the number of executed layers based on input difficulty.
Such conditional execution allows total model capacity to scale with the number of experts or layers without a proportional increase in per-input compute. 
It also enables different inputs to specialize in different parameter subsets, leading to improved efficiency and performance across language and vision tasks.
However, existing methods primarily perform routing at the token or layer level within a fixed architecture. 
As a result, higher-level design choices—such as the allocation of computation across feature scales, network depth, and feature compression—remain uniform across inputs. 
In contrast, our approach performs routing at the architectural level, enabling timestep-conditioned adaptation along these dimensions.

\section{Preliminaries}

\paragraph{Diffusion Models.}
We consider a standard forward noising process at timestep $t$:
\begin{equation}
x_t = \alpha_t x_0 + \sigma_t \epsilon, \quad \epsilon \sim \mathcal{N}(0, I),
\end{equation}
and train a network $f_\theta$ to predict a target (e.g., velocity $v$)~\cite{karras2022elucidating}:
\begin{equation}
\mathcal{L} = \mathbb{E}_{t, x_0, \epsilon} \left[
\| f_\theta(x_t, t, c_t) - v \|^2
\right],
\end{equation}
Here, $c_t$ denotes the conditioning signal, including timestep information and optional inputs such as text embeddings. 
During inference, samples are generated by iteratively applying the learned denoising function.

\paragraph{Mamba.}
Mamba~\cite{gu2023mamba} is a selective state space model that updates hidden states sequentially~\cite{gu2021efficiently}:
\begin{equation}
h_i = A_i h_{i-1} + B_i x_i, \quad y_i = C_i h_i,
\end{equation}
where $(A_i, B_i, C_i)$ are input-dependent parameters. 
In practice, Mamba blocks are used with residual connections, preserving input information while enabling progressive feature transformation. 
Stacking multiple blocks increases the effective receptive field, allowing deeper configurations to capture stronger global dependencies, whereas shallower configurations preserve more local structure.

\section{Mixture-of-Hierarchical Experts}

\subsection{Overview}

\begin{figure}[t]
  \centering
  \includegraphics[width=\linewidth]{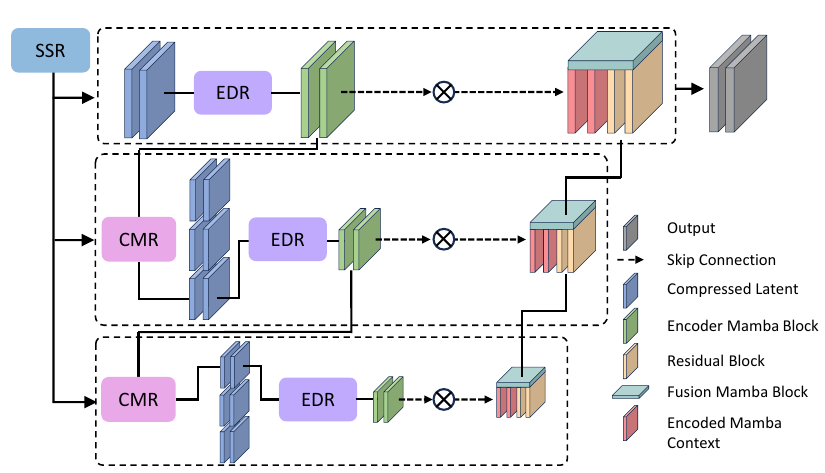}
  \caption{
    Overview of Mixture-of-Hierarchical Experts (MoH).
    MoH treats a hierarchical backbone as a structured expert space and
    dynamically constructs a timestep-dependent computation path via routing
    over architectural decisions. 
    }

  \label{fig:architecture}
\end{figure}

We propose \emph{Mixture-of-Hierarchical Experts (MoH)}, a Mamba-based
diffusion backbone that organizes Mamba computation into a spatial hierarchy.
As illustrated in Fig.~\ref{fig:architecture}, the encoder performs Mamba
scanning across multiple resolutions, producing hierarchical representations
with progressively different spatial scales.

MoH interprets the architectural choices created by this hierarchy as a
structured expert space.
Given the current denoising state, SSR selects the active hierarchical stages,
while CMR and EDR adapt feature transformation and Mamba propagation depth
within the selected stages.
These routing decisions are coordinated by the integrated routing controller
(IRC), enabling complementary adaptation across routing spaces for the
current denoising state.

The lowest active stage serves as a dynamic bottleneck.
From this bottleneck, the decoder progressively upsamples and fuses the routed
encoder representations to reconstruct the output in a coarse-to-fine manner.
The following sections describe the hierarchical Mamba architecture, routing
mechanism, routing modules, and prediction head in detail.

\subsection{Hierarchical Mamba Architecture}

MoH employs an $S$-stage hierarchical encoder that progressively forwards
features across multiple spatial resolutions.
Given the input feature $z_s$ at stage $s$, EDR first determines the
stage-wise Mamba computation and produces the processed representation
$h_s$. CMR then transforms and spatially compresses $h_s$ to construct
the input $z_{s+1}$ for the next stage:
\begin{equation}
\begin{aligned}
z_{s+1} =
\operatorname{CMR}_s
\left(
h_s,c_t,\alpha^{\mathrm{CMR}}_{t,s}
\right),
\quad
h_s =
\operatorname{EDR}_s
\left(
z_s,c_t,\alpha^{\mathrm{EDR}}_{t,s}
\right), 
\qquad s=1,\ldots,S-1.
\end{aligned}
\label{eq:hierarchy}
\end{equation}
Here, $c_t$ denotes the conditioning signal at timestep $t$, incorporating
the timestep embedding and optional conditions such as text embeddings,
while $\alpha^{\mathrm{EDR}}_{t,s}$ and
$\alpha^{\mathrm{CMR}}_{t,s}$ denote the corresponding routing decisions.
Importantly, the stages do not operate as independent multi-scale branches.
Instead, they form a sequential hierarchical forwarding path:
each stage processes the representation received from the previous scale,
and its routed output is subsequently transformed and forwarded to the
next, lower-resolution stage.
Consequently, the representation constructed at each stage also determines
the information propagated to deeper stages.

As features are forwarded through the hierarchy, their spatial resolution
progressively decreases.
By scanning at multiple resolutions, the hierarchy provides explicit
multi-scale spatial structure and allows each stage to use relatively shallow
Mamba stacks, since lower-resolution stages can capture broader spatial context
without relying solely on additional Mamba depth.
This progressive forwarding enables the model to capture complementary
representations from global semantics to fine details.

For text-conditioned generation, textual information is incorporated
throughout this hierarchical forwarding process.
In the encoder, text embeddings are injected through cross-attention during
stage-wise feature processing, allowing the intermediate representations
at different resolutions to be conditioned on the input text.
In the decoder, stage-wise projections of the text embedding are used during
coarse-to-fine reconstruction, so that textual conditioning is preserved
as hierarchical features are progressively integrated across resolutions.

\subsection{Routing Mechanism: Integrated Routing Controller (IRC)}
\label{sec:routing}

\begin{figure}[t]
  \centering
  \includegraphics[width=\linewidth]{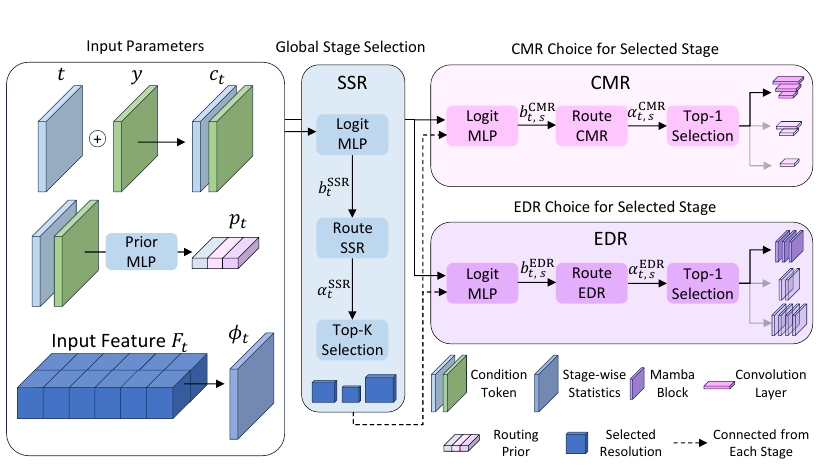}
  \caption{
    Integrated routing mechanism of MoH.
    A shared conditioning signal and routing prior coordinate
    SSR, CMR, and EDR to adapt stage selection, feature mixing,
    and Mamba propagation depth.
  }
  \label{fig:routing_mechanism}
\end{figure}

As shown in Fig.~\ref{fig:routing_mechanism}, we employ a unified routing framework that adapts hierarchical computation
to the current denoising state.
Given timestep $t$ and conditioning signal $y$, we construct a shared
conditioning representation $c_t$ and extract stage-wise statistics $\phi_t$
from the input feature $F_t$.
The IRC additionally predicts a global scale prior $p_t$, which provides
shared routing context across the three routing modules.
Without IRC, each router is optimized independently without this shared
routing prior, whereas IRC couples their decisions through $p_t$ to encourage
coordinated optimization across routing spaces.
Based on these signals, SSR, CMR, and EDR make specialized decisions for
stage selection, compression and mixing, and Mamba depth, respectively.

\subsection{Routing Modules}
\label{sec:routing_module}

\paragraph{Stage Selection.}
SSR selects a subset of hierarchical stages via adaptive sparse routing.
Given routing logits $b^{\mathrm{SSR}}_t$, we compute activation probabilities and select stages using a threshold $\tau$:
\begin{equation}
\rho_{t,r}
=
\mathrm{sigmoid}(b^{\mathrm{SSR}}_{t,r}),
\quad r \in \mathcal{S},
\qquad
m_{t,r}^{(0)}
=
\mathbf{1}[\rho_{t,r} > \tau],
\quad
k_t^{(0)}
=
\sum_r m_{t,r}^{(0)}.
\end{equation}
where $\mathcal{S}$ denotes the set of candidate stage resolutions.
To prevent degenerate sparsity, we enforce a minimum number $k_{\min}$ of active stages:
\begin{equation}
m_{t,r}
=
\begin{cases}
m_{t,r}^{(0)}, & k_t^{(0)} \ge k_{\min}, \\
\mathbf{1}[r \in \mathrm{Top\text{-}K}_{k_{\min}}(b^{\mathrm{SSR}}_t)],
& k_t^{(0)} < k_{\min}.
\end{cases}
\end{equation}
We normalize the hard selection and activation probabilities and apply a
straight-through estimator~\citep{bengio2013estimating} to obtain the final stage-selection weights:
\begin{equation}
\tilde{m}_{t,r}
=
\frac{m_{t,r}}{\sum_j m_{t,j}},
\qquad
\tilde{\rho}_{t,r}
=
\frac{\rho_{t,r}}{\sum_j \rho_{t,j}},
\qquad
\alpha^{\mathrm{SSR}}_{t,r}
=
\tilde{m}_{t,r}
+
\tilde{\rho}_{t,r}
-
\mathrm{sg}(\tilde{\rho}_{t,r}).
\label{eq:ssr_ste}
\end{equation}

The selected stage set
$\mathcal{S}_t=\{r\in\mathcal{S}\mid\alpha^{\mathrm{SSR}}_{t,r}>0\}$
defines the active representation levels, and the deepest stage determines the bottleneck resolution.
This dynamic bottleneck enables adaptive control over the level of abstraction, using deeper stages for global structure modeling and shallower stages for fine-grained denoising.

\paragraph{Feature Mixing and Compression.}
CMR selects a transformation branch via Top-$1$ routing:
\begin{equation}
\rho^{\mathrm{CMR}}_{t,s}
=
\mathrm{softmax}\!\left(b^{\mathrm{CMR}}_{t,s}\right),
\qquad
\alpha^{\mathrm{CMR}}_{t,s}
=
\mathrm{Top\text{-}1}\!\left(\rho^{\mathrm{CMR}}_{t,s}\right).
\end{equation}
where $b^{\mathrm{CMR}}_{t,s}$ denotes the routing logits.
CMR is trained using the same straight-through formulation as
Eq.~\ref{eq:ssr_ste}.
We define three transformation presets, \emph{weak}, \emph{base}, and
\emph{strong}, corresponding to convolutional depths of $0$, $1$, and $2$,
respectively, before a shared stride-2 downsampling operation.
These presets control the amount of local spatial processing applied
before Mamba operates on the compressed representation.
Consequently, CMR provides a CNN-like spatial inductive bias whose strength
can be adapted to the current denoising state, rather than relying solely on
a fixed sequential scan for spatial interaction.
CMR is applied when constructing the $16\times16$ and $8\times8$
hierarchical representations.

\paragraph{Mamba Scanning Depth.}
EDR selects the number of Mamba blocks via Top-$1$ routing:
\begin{equation}
\rho^{\mathrm{EDR}}_{t,s}
=
\mathrm{softmax}\!\left(b^{\mathrm{EDR}}_{t,s}\right),
\qquad
\alpha^{\mathrm{EDR}}_{t,s}
=
\mathrm{Top\text{-}1}\!\left(\rho^{\mathrm{EDR}}_{t,s}\right).
\end{equation}
where $b^{\mathrm{EDR}}_{t,s}$ denotes the routing logits.
EDR is trained using the same straight-through formulation as
Eq.~\ref{eq:ssr_ste}.
We define \emph{shallow}, \emph{base}, and \emph{deep}
configurations using shared-prefix Mamba blocks.
Deeper routes extend the same shared prefix with additional Mamba blocks
according to the selected preset; detailed stage-wise configurations are
provided in Table~\ref{tab:impl}.

Each additional Mamba block applies another input-dependent selective state
transition, so the selected depth directly controls how information is repeatedly
 propagated and aggregated along the scan path.
Previous observations in Vision Mamba~\citep{huang2025stochastic} further suggest that deeper layers tend to
form higher-level representations, whereas shallower
layers retain more localized information.
EDR therefore treats Mamba propagation depth as a denoising-state-dependent
control axis, rather than merely varying generic network capacity.

\paragraph{Discussion.}
This asymmetric routing design reflects the distinct functional roles of each module, enabling complementary adaptation across representation, feature transformation, and computational depth. 
Together, these coordinated routing mechanisms allow the model to jointly adapt representation and computation across timesteps, resulting in a more efficient and expressive denoising process.

\subsection{Prediction Head}

The decoder reconstructs the output by progressively integrating hierarchical representations in a coarse-to-fine manner.
Starting from the bottleneck representation, it iteratively upsamples and refines features at each stage. At each stage, the upsampled decoder feature is fused with the corresponding routed encoder feature via gated summation:
\begin{align}
\hat{u}_{s-1} =
\operatorname{Up}(u_s) +
G_{s-1} \odot \tilde{z}_{s-1}, 
\qquad 
u_{s-1} = M_{s-1}(\hat{u}_{s-1}, c_t),
\end{align}
where stage $s$ denotes a lower-resolution level and $s-1$ a higher-resolution level.
Here, $u_s$ denotes the decoder feature at stage $s$, and $\hat{u}_{s-1}$ is the fused feature obtained by combining the upsampled decoder feature with the routed encoder feature at stage $s-1$.
$\tilde{z}_{s-1}$ is the routed encoder feature, $G_{s-1}$ is a learnable gating function, and $M_{s-1}$ is a Mamba block for feature refinement.

The fusion combines low-resolution semantic context from the decoder with higher-resolution gated encoder features, while the Mamba block refines the fused representation by integrating global context and local details.
Importantly, the encoder features $\tilde{z}_{s-1}$ are not raw activations but outputs of hierarchical processing via EDR, which already incorporate Mamba-based transformations.
Thus, the decoder operates on multi-level representations encoding both semantic structure and fine-grained details.
Under conditioning, both encoder and decoder features are modulated by the shared signal $c_t$, and the refinement step further integrates this information.
This enables the reconstruction process to adapt both feature integration and refinement based on the input condition.

\section{Experiments}

\subsection{Datasets and Training Details}
\label{sec:training_details}

\paragraph{Datasets.}
We conduct experiments on CelebA-HQ $256\times256$~\citep{karras2018progressive} and MS-COCO $256\times256$~\citep{lin2014microsoft}.
For CelebA-HQ, we use precomputed latent representations, where images are encoded into a $32\times32\times4$ latent space using the Stable Diffusion v1.5 VAE~\citep{kingma2013auto, rombach2022high}.
For MS-COCO, we use the 2014 split with text conditioning. Each sample consists of a latent image representation ($32\times32\times4$) and a CLIP text embedding~\citep{radford2021learning} of dimension 768.

\paragraph{Experiment Settings.}
We adopt velocity prediction~\citep{karras2022elucidating} with timesteps sampled from $t \sim \mathcal{U}[0,1]$.
Models are trained with AdamW~\citep{loshchilov2017decoupled} using mixed precision and EMA (decay $=0.9999$).
We use the adaptive Dormand--Prince (DOPRI5) ODE
solver~\cite{song2021denoising,chen2018neural}
with 50 uniformly spaced output time points for validation
during training and 250 for final Fr\'echet Inception
Distance (FID)~\cite{heusel2017gans}  evaluation.
All ablations are conducted consistently with AMP-FP16, while the final models use AMP-BF16 for improved numerical stability. 
We explicitly report these settings since prior Mamba baselines specify only mixed-precision training.
Batch sizes are 64 for CelebA-HQ and 256 for MS-COCO.
Additional details are provided in Appendix~\ref{app:details}.

\paragraph{Evaluation.}
We report Fr\'echet Inception Distance (FID) as the primary evaluation metric~\citep{heusel2017gans}.
We additionally report IS~\citep{salimans2016improved}, sFID~\citep{nash2021generating}, and FDD~\citep{stein2023exposing} for comprehensive evaluation.
All FID results are computed using the EMA model.

\subsection{Results on Image Generation}

\begin{table}[t]
\centering
\caption{Generation quality and model complexity of diffusion backbones
on CelebA-HQ $256\times256$.
Except for ZigMa, all models are trained for 100K steps under identical training settings. The ZigMa FID is taken from the original paper.}
\label{tab:celeb}
\begin{tabular}{lcccc}
\toprule
Method & Backbone & FID$^{5k}$ $\downarrow$ & FLOPs (G) $\downarrow$ & Params (M) $\downarrow$\\
\midrule
GSPN-B/2~\citep{wang2025parallel} & Propagation & 21.00 & 36.17 & 141 \\
GSPN-L/2 & Propagation & 20.71 & 118.14 & 461 \\
SiT-B/2~\citep{ma2024sit} & Transformer & 17.30 & \textbf{23.02} & 129 \\
SiT-L/2 & Transformer & 15.65 & 80.74 & 456 \\
ZigMa~\citep{hu2024zigma} & Mamba & 14.27 & 97.52 & 133 \\
\midrule
MoH-S (ours) & Mamba & 9.16 & 35.79 & \textbf{57} \\
MoH-B (ours) & Mamba & \textbf{7.99} & 80.88 & 129 \\
\bottomrule
\end{tabular}
\end{table}

\begin{table}[t]
\centering

\begin{minipage}[t]{0.48\linewidth}
\vspace{0pt}
\centering
\caption{Comparison of Mamba-based diffusion backbones on text-conditional image generation on MS-COCO $256\times256$.
MoH-B follows the training protocol of
ZigMa~\citep{hu2024zigma}.
}
\label{tab:coco}

\setlength{\tabcolsep}{3pt}
\begin{tabular}{lcc}
\toprule
Method & Venue & FID$^{5k}$ $\downarrow$ \\
\midrule
Vision Mamba~\citep{zhu2024vision} & ICML'24 & 60.20 \\
ZigMa~\citep{hu2024zigma} & ECCV'24 & 41.80 \\
U-Shape Mamba~\citep{ergasti2025u} & CVPRW'25 & 39.10 \\
\midrule
MoH-B (ours) & -- & \textbf{20.00} \\
\bottomrule
\end{tabular}
\end{minipage}
\hfill
\begin{minipage}[t]{0.48\linewidth}
\vspace{0pt}
\centering
\caption{
Inference efficiency comparison across models.
\textbf{Thr.} denotes denoiser evaluations per second,
\textbf{Lat.} denotes mean latency per denoiser evaluation
(milliseconds), and \textbf{Mem.} denotes peak GPU memory
usage (MiB).
}
\label{tab:flop_c}

\setlength{\tabcolsep}{3pt}
\begin{tabular}{lccc}
\toprule
Model & Thr. $\uparrow$ & Lat. $\downarrow$ & Mem. $\downarrow$ \\
\midrule
ZigMa~\citep{hu2024zigma} & 51.170 & 19.543 & 573.32 \\
MoH-B & \textbf{66.244} & \textbf{15.096} & \textbf{545.12} \\
\bottomrule
\end{tabular}
\end{minipage}

\end{table}

\paragraph{CelebA-HQ $256\times256$.}
As shown in Table~\ref{tab:celeb}, all models other than ZigMa are trained for 100K steps under identical settings, while the ZigMa result is taken from the original paper.
MoH-B achieves an FID of 7.99, substantially improving over the 14.27 FID of ZigMa~\citep{hu2024zigma}, while using 129M parameters and 80.88G FLOPs, compared with 133M and 97.52G for ZigMa.
MoH also consistently outperforms both Propagation-based GSPN~\citep{wang2025parallel} and Transformer-based SiT~\citep{ma2024sit} across the compared model scales.
These results demonstrate that hierarchical scanning Mamba architecture with timestep-conditioned routing substantially improves generation quality without relying on increased model scale or computation.

\paragraph{MS-COCO $256\times256$.}
We evaluate MoH on the more complex MS-COCO dataset.
As shown in Table~\ref{tab:coco}, MoH-B achieves an FID of 20.00, substantially outperforming prior Mamba-based models, with 60.20 for Vision Mamba~\citep{zhu2024vision}, 41.80 for ZigMa~\citep{hu2024zigma}, and 39.10 for U-Shape Mamba~\citep{ergasti2025u}.
Unlike MoH, U-Shape Mamba~\citep{ergasti2025u} employs a U-shaped encoder--decoder hierarchy over Mamba features, rather than treating multiple spatial resolutions as Mamba scanning spaces.
The baseline results are adopted from the comparisons reported in the corresponding prior work.
For a controlled comparison, MoH-B follows the comparable model scale as ZigMa; a more specific comparison of each model is provided in Appendix~\ref{app:detail_size}.
These results demonstrate the effectiveness of timestep-conditioned hierarchical routing for complex, multi-object generation, which requires capturing both global semantics and fine-grained details.

\begin{figure}[t]
\centering
\begin{minipage}{0.32\linewidth}
    \centering
    \includegraphics[width=\linewidth]{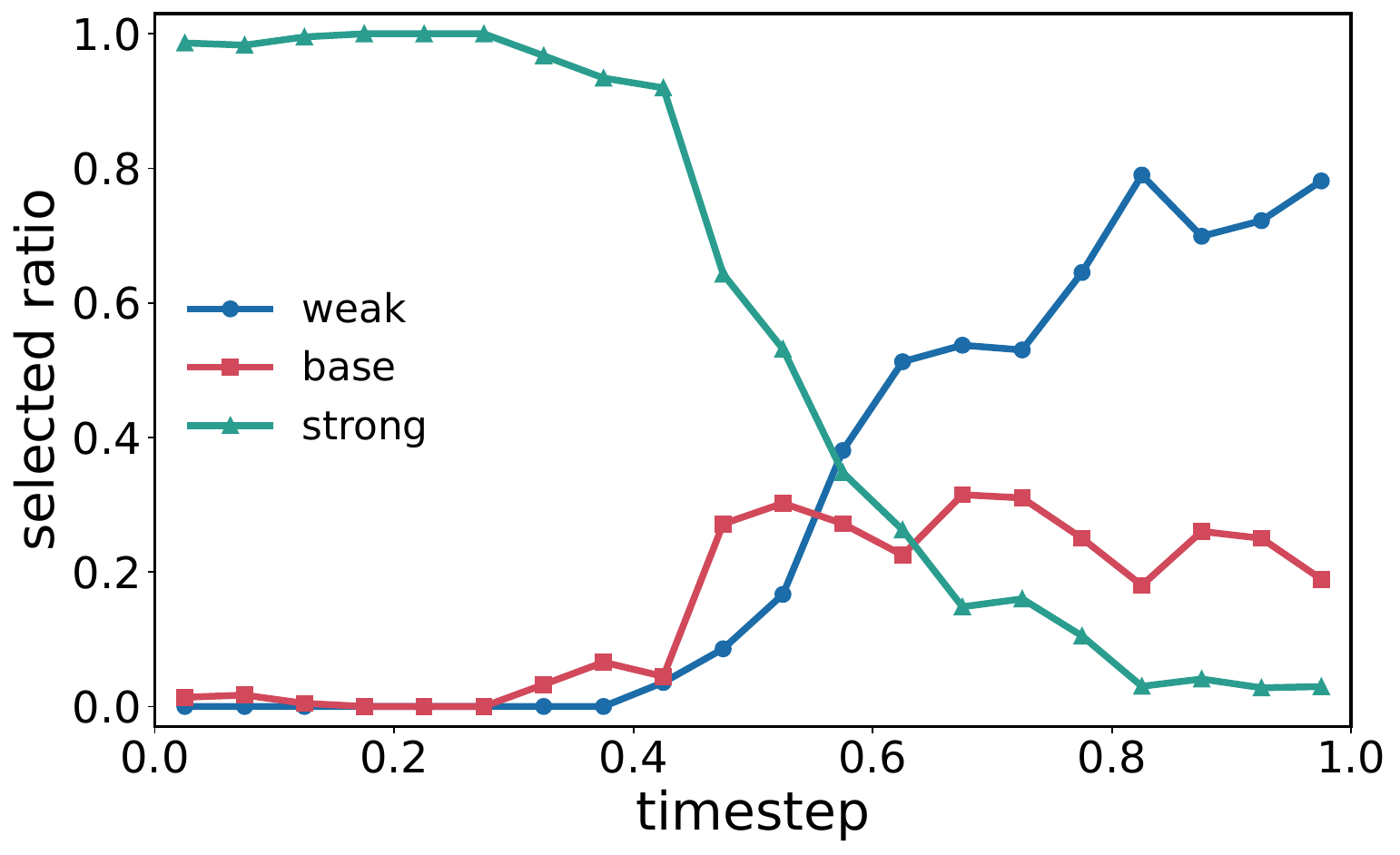}
    \caption{CMR behavior at stage 2 ($16\times16$ resolution).}
    \label{fig:cmr16}
\end{minipage}
\hfill
\begin{minipage}{0.32\linewidth}
    \centering
    \includegraphics[width=\linewidth]{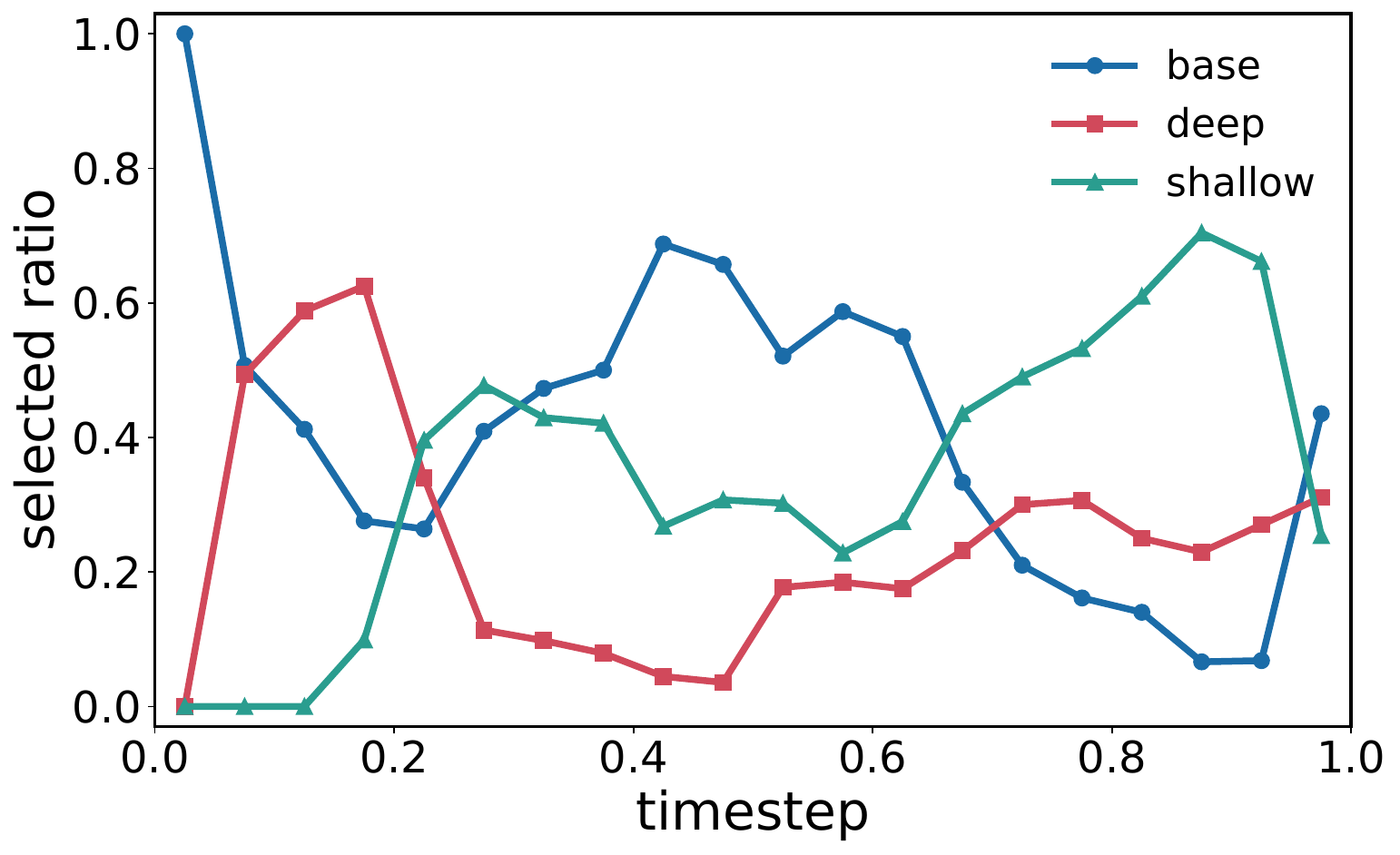}
    \caption{EDR behavior at stage 2 ($16\times16$ resolution).}
    \label{fig:edr16}
\end{minipage}
\hfill
\begin{minipage}{0.32\linewidth}
    \centering
    \includegraphics[width=\linewidth]{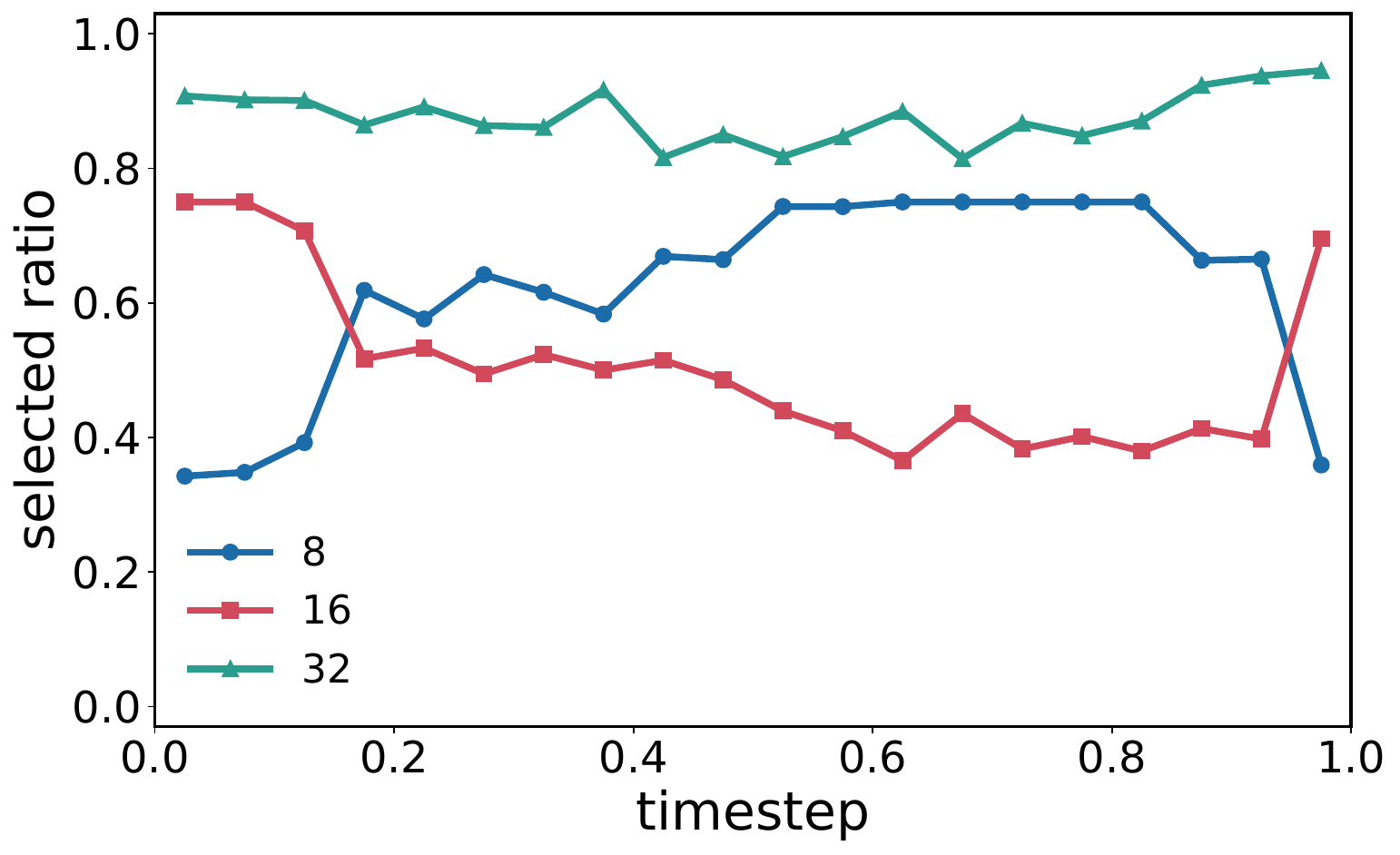}
    \caption{SSR behavior across timesteps.}
    \label{fig:ssr}
\end{minipage}

\end{figure}

\paragraph{Efficiency.}
We further evaluate the inference efficiency of MoH-B against ZigMa,
where ZigMa refers to the ZigMa configuration reported in
Table~\ref{tab:celeb}.
All measurements are conducted with the CelebA-HQ generation checkpoints
at batch size 1.
As shown in Table~\ref{tab:flop_c}, MoH-B improves
throughput from 51.170 to 66.244 denoiser evaluations
per second while reducing the mean inference latency
from 19.543 ms to 15.096 ms per denoiser evaluation.
This corresponds to a 29.5\% increase in throughput and a 22.8\% reduction
in inference latency.
MoH-B also reduces peak GPU memory usage from 573.32 MiB to 545.12 MiB.
Together with the improvements in generation quality and model complexity
reported in Table~\ref{tab:celeb}, these results demonstrate that MoH
achieves more efficient inference without relying on increased model scale
or computation.

\subsection{Ablation Study}
\label{sec:ablation}

\begin{table}[t]
\centering

\begin{minipage}[t]{0.48\linewidth}
\vspace{0pt}
\centering
\caption{
Scan strategy ablation on CelebA-HQ $256\times256$,
varying only the scan in a fixed $(32,16,8)$ hierarchy.
}
\label{tab:ablation_scan}

\begin{tabular*}{\linewidth}{@{\extracolsep{\fill}}lrr@{}}
\toprule
Model & Scan type & FID$^{5k}$ $\downarrow$ \\
\midrule
Hierarchy-only & zigzagN8~\citep{hu2024zigma} & 12.37 \\
Hierarchy-only & v2~\citep{zhu2024vision} & \textbf{11.93} \\
\bottomrule
\end{tabular*}
\end{minipage}
\hfill
\begin{minipage}[t]{0.48\linewidth}
\vspace{0pt}
\centering
\caption{
Ablation of hierarchical stage configu-
rations on CelebA-HQ $256\times256$.
}
\label{tab:ablation_hier}

\begin{tabular*}{\linewidth}{@{\extracolsep{\fill}}lcr@{}}
\toprule
Model & Stages & FID$^{5k}$ $\downarrow$ \\
\midrule
\makecell[l]{ZigMa~\citep{hu2024zigma}} & -- & 14.27 \\
\midrule
\multirow{3}{*}{Hierarchy-only}
& $(32,16)$ & 13.17 \\
& $\mathbf{(32,16,8)}$ & \textbf{11.93} \\
& $(32,16,8,4)$ & 12.64 \\
\bottomrule
\end{tabular*}
\end{minipage}

\end{table}

\paragraph{Hierarchical Architecture.}
We evaluate the effect of hierarchical modeling and stage configuration.
As shown in Table~\ref{tab:ablation_hier}, introducing a two-stage hierarchy
$(32,16)$ without routing reduces FID from 14.27 (ZigMa) to 13.17.
Adding the $8\times8$ stage further reduces FID to 11.93,
demonstrating the benefit of hierarchical modeling even without adaptive routing.
However, extending the hierarchy to $(32,16,8,4)$ worsens FID to 12.64,
indicating that increasing hierarchy depth is not uniformly beneficial.
We therefore adopt the three-stage configuration $(32,16,8)$,
which achieves the lowest FID among the evaluated configurations,
and exclude the $4\times4$ stage from the routing candidate set.

\paragraph{Scan Strategy.}
We evaluate the sensitivity to scanning patterns in the hierarchical architecture.
As shown in Table~\ref{tab:ablation_scan}, different scanning strategies yield similar performance (12.37 vs.\ 11.93), indicating that the proposed formulation substantially reduces scan-order bias.
This contrasts with prior scanning strategy-based approaches, where performance is highly sensitive to traversal design~\citep{zhu2024vision, liu2024vmamba, huang2024localmambavisualstatespace, hu2024zigma}.

\begin{table}[t]
\caption{
Ablation study of routing components on CelebA-HQ $256\times256$.
All routing ablations use the $(32,16,8)$ hierarchy, which achieves the best FID$^{5k}$ among the evaluated stage configurations.
Each module provides complementary gains, and the integrated controller achieves the best FID$^{5k}$ $\downarrow$ performance.
}
  \label{tab:ablation}
  \centering
  \begin{tabular}{lcccccccc}
    \toprule
    Model
    & SSR
    & CMR
    & EDR
    & IRC
    & FID$^{5k}$ $\downarrow$
    & sFID$^{5k}$ $\downarrow$
    & FDD$^{5k}$ $\downarrow$
    & IS$^{5k}$ $\uparrow$ \\
    \midrule
    MoH-B & top-3      & --         & --         & --         & 11.93 & 10.56 & 3.45 & 3.04 \\
    MoH-B & top-3      & \checkmark & --         & --         & 10.60 & 9.16  & 2.70 & 2.95 \\
    MoH-B & top-3      & --         & \checkmark & --         & 10.81 & 8.93  & 2.93 & 2.80 \\
    MoH-B & top-3      & \checkmark & \checkmark & --         & 11.00 & 9.22  & 3.14 & 2.86 \\
    MoH-B & top-3      & \checkmark & \checkmark & \checkmark & 9.51  & 8.39  & 2.46 & 2.91 \\
    \midrule
    MoH-B (full) & adaptive-$k$ & \checkmark & \checkmark & \checkmark
        & \textbf{9.28} & 8.50 & 2.74 & 2.95 \\
    \bottomrule
  \end{tabular}
\end{table}

\paragraph{Routing Components.}
As shown in Table~\ref{tab:ablation}, CMR and EDR independently improve the fixed hierarchical baseline, reducing FID from 11.93 to 10.60 and 10.81, respectively.
However, simply combining the two routers without IRC does not preserve these gains, yielding a worse FID of 11.00.
This indicates that increasing routing capacity alone is insufficient, since spatial mixing and Mamba propagation depth jointly determine the resulting computation path and therefore require coordinated decisions.
Introducing IRC substantially improves the joint configuration from 11.00 to 9.51.
Further enabling adaptive-$k$ SSR reduces FID to 9.28, showing an additional benefit from dynamically selecting the active hierarchical stages. 
Note that the 9.28 FID in Table~\ref{tab:ablation} uses the same MoH-B architecture reported in Table~\ref{tab:celeb}; the ablation result is obtained with AMP-FP16, while the final 7.99 result uses AMP-BF16.

\begin{table}[t]
\centering
\caption{
Conditional EDR routing under CMR decisions during early denoising
(timestep $t\in[0,0.33]$).
}
\label{tab:conditional_cmr_edr_early}

\begin{tabular}{llccc}
\toprule
Model & CMR & \multicolumn{3}{c}{EDR decision (\%)} \\
\cmidrule(lr){3-5}
& & shallow & base & deep \\
\midrule
\multirow{3}{*}{w/o IRC}
& weak   & 0.0 & 0.0 & \textbf{100.0} \\
& base   & 0.0 & 0.0 & \textbf{100.0} \\
& strong & 0.0 & 0.0 & \textbf{100.0} \\
\midrule
\multirow{3}{*}{with IRC}
& weak   & 24.8 & \textbf{74.5} & 0.7 \\
& base   & 12.4 & 33.3 & \textbf{54.3} \\
& strong & 38.7 & 14.0 & \textbf{47.3} \\
\bottomrule
\end{tabular}
\end{table}

\paragraph{Coordination of Routing Components.}
We define coordination as complementary routing between CMR and EDR,
rather than independent optimization of their individual decisions.
This dependency naturally follows the hierarchical computation order:
CMR first determines how features are spatially mixed and compressed,
and EDR subsequently determines the Mamba propagation depth for the
resulting representation.
Therefore, an effective EDR decision should account for the spatial
configuration produced by CMR.

This distinction is reflected in the learned routing behavior
shown in Table~\ref{tab:conditional_cmr_edr_early}.
Without IRC, EDR exhibits routing patterns similar to the independently
trained EDR-only policy and remains largely insensitive to the preceding
CMR choice.
In contrast, with IRC, the EDR distribution changes according to the
selected CMR configuration, indicating that the propagation depth is adapted
complementarily to the spatial processing already performed by CMR.
Independently trained EDR-only routing behavior is provided in
Appendix Table~\ref{tab:edr_timestep}.
This behavioral difference is consistent with the ablation in
Table~\ref{tab:ablation}: jointly enabling CMR and EDR without coordination
does not preserve their individual gains, while introducing IRC improves
FID from 11.00 to 9.51.

\paragraph{Routing Behaviors.}
The learned policies also exhibit a structured evolution over the denoising
trajectory.
As shown in Figs.~\ref{fig:cmr16}--\ref{fig:ssr}, CMR progressively shifts
toward weaker spatial mixing, EDR adapts its propagation depth, and SSR
utilizes multiple hierarchical representations without collapsing to a
single scale.
Together, these behaviors are consistent with the coarse-to-fine nature of
diffusion, with the architectural computation path evolving as denoising
progresses.
Additional routing behaviors across timesteps and hierarchical stages are
analyzed in Appendix~\ref{app:routing_coordination}.

\section{Conclusion}

We present \textbf{Mixture-of-Hierarchical Experts (MoH)}, a Mamba-based diffusion backbone that improves both generation quality and efficiency through timestep-conditioned hierarchical routing. 
By treating hierarchical representations as a structured expert space, MoH dynamically selects feature levels, transformation strength, and Mamba depth to match the evolving requirements of the denoising process.
MoH achieves consistent improvements over both Transformer- and Mamba-based baselines~\cite{ma2024sit, hu2024zigma}, with particularly large gains on complex datasets such as MS-COCO~\cite{lin2014microsoft}. 
These results demonstrate that coordinated adaptation across representation and computation is crucial for modeling complex generative processes.
More broadly, our findings suggest that the limitations of Mamba in vision stem from the lack of adaptive mechanisms rather than the architecture itself. 
By introducing architectural-level routing, MoH provides a flexible and scalable framework, highlighting \emph{adaptive architectural routing} as a promising direction for generative modeling.

\section*{Acknowledgements}
This work was supported in part by the National Research Foundation of Korea (NRF) grant funded by the Korea government (MSIT) (RS-2024-00358935, 50\%) and in part by the Institute of Information \& Communications Technology Planning \& Evaluation (IITP)-ITRC (Information Technology Research Center) grant funded by the Korea government (MSIT) (IITP-2026-RS-2023-00260098, 50\%).

\bibliographystyle{plainnat}
\bibliography{references}

@article{ho2020denoising,
  title={Denoising diffusion probabilistic models},
  author={Ho, Jonathan and Jain, Ajay and Abbeel, Pieter},
  journal={Advances in Neural Information Processing Systems},
  volume={33},
  pages={6840--6851},
  year={2020}
}

@inproceedings{rombach2022high,
  title={High-resolution image synthesis with latent diffusion models},
  author={Rombach, Robin and Blattmann, Andreas and Lorenz, Dominik and Esser, Patrick and Ommer, Bj{\"o}rn},
  booktitle={Proceedings of the IEEE/CVF Conference on Computer Vision and Pattern Recognition},
  pages={10684--10695},
  year={2022}
}

@article{gu2023mamba,
  title={Mamba: Linear-time sequence modeling with selective state spaces},
  author={Gu, Albert and Dao, Tri},
  journal={arXiv preprint arXiv:2312.00752},
  year={2023}
}

@inproceedings{zhu2024vision,
  title={Vision Mamba: Efficient Visual Representation Learning with Bidirectional State Space Model},
  author={Zhu, Lianghui and Liao, Bencheng and Zhang, Qian and Wang, Xinlong and Liu, Wenyu and Wang, Xinggang},
  booktitle={International Conference on Machine Learning},
  pages={62429--62442},
  year={2024},
  organization={PMLR}
}

@inproceedings{hu2024zigma,
  title={Zigma: A dit-style zigzag mamba diffusion model},
  author={Hu, Vincent Tao and Baumann, Stefan Andreas and Gui, Ming and Grebenkova, Olga and Ma, Pingchuan and Fischer, Johannes and Ommer, Bj{\"o}rn},
  booktitle={European Conference on Computer Vision},
  pages={148--166},
  year={2024},
  organization={Springer}
}

@inproceedings{peebles2023scalable,
  title={Scalable diffusion models with transformers},
  author={Peebles, William and Xie, Saining},
  booktitle={Proceedings of the IEEE/CVF International Conference on Computer Vision},
  pages={4195--4205},
  year={2023}
}

@inproceedings{bao2023all,
  title={All are worth words: A vit backbone for diffusion models},
  author={Bao, Fan and Nie, Shen and Xue, Kaiwen and Cao, Yue and Li, Chongxuan and Su, Hang and Zhu, Jun},
  booktitle={Proceedings of the IEEE/CVF Conference on Computer Vision and Pattern Recognition},
  pages={22669--22679},
  year={2023}
}

@inproceedings{ronneberger2015u,
  title={U-net: Convolutional networks for biomedical image segmentation},
  author={Ronneberger, Olaf and Fischer, Philipp and Brox, Thomas},
  booktitle={International Conference on Medical Image Computing and Computer-Assisted Intervention},
  pages={234--241},
  year={2015},
  organization={Springer}
}

@article{shazeer2017outrageously,
  title={Outrageously large neural networks: The sparsely-gated mixture-of-experts layer},
  author={Shazeer, Noam and Mirhoseini, Azalia and Maziarz, Krzysztof and Davis, Andy and Le, Quoc and Hinton, Geoffrey and Dean, Jeff},
  journal={arXiv preprint arXiv:1701.06538},
  year={2017}
}

@inproceedings{lin2014microsoft,
  title={Microsoft coco: Common objects in context},
  author={Lin, Tsung-Yi and Maire, Michael and Belongie, Serge and Hays, James and Perona, Pietro and Ramanan, Deva and Doll{\'a}r, Piotr and Zitnick, C Lawrence},
  booktitle={European Conference on Computer Vision},
  pages={740--755},
  year={2014},
  organization={Springer}
}

@inproceedings{
karras2018progressive,
title={Progressive Growing of {GAN}s for Improved Quality, Stability, and Variation},
author={Tero Karras and Timo Aila and Samuli Laine and Jaakko Lehtinen},
booktitle={International Conference on Learning Representations},
year={2018},
url={https://openreview.net/forum?id=Hk99zCeAb},
}

@article{kingma2013auto,
  title={Auto-encoding variational bayes},
  author={Kingma, Diederik P and Welling, Max},
  journal={arXiv preprint arXiv:1312.6114},
  year={2013}
}

@inproceedings{radford2021learning,
  title={Learning transferable visual models from natural language supervision},
  author={Radford, Alec and Kim, Jong Wook and Hallacy, Chris and Ramesh, Aditya and Goh, Gabriel and Agarwal, Sandhini and Sastry, Girish and Askell, Amanda and Mishkin, Pamela and Clark, Jack and others},
  booktitle={International Conference on Machine Learning},
  pages={8748--8763},
  year={2021},
  organization={PMLR}
}

@article{heusel2017gans,
  title={Gans trained by a two time-scale update rule converge to a local nash equilibrium},
  author={Heusel, Martin and Ramsauer, Hubert and Unterthiner, Thomas and Nessler, Bernhard and Hochreiter, Sepp},
  journal={Advances in Neural Information Processing Systems},
  volume={30},
  year={2017}
}

@article{salimans2016improved,
  title={Improved techniques for training gans},
  author={Salimans, Tim and Goodfellow, Ian and Zaremba, Wojciech and Cheung, Vicki and Radford, Alec and Chen, Xi},
  journal={Advances in Neural Information Processing Systems},
  volume={29},
  year={2016}
}

@article{loshchilov2017decoupled,
  title={Decoupled weight decay regularization},
  author={Loshchilov, Ilya and Hutter, Frank},
  journal={arXiv preprint arXiv:1711.05101},
  year={2017}
}

@article{chen2018neural,
  title={Neural ordinary differential equations},
  author={Chen, Ricky TQ and Rubanova, Yulia and Bettencourt, Jesse and Duvenaud, David K},
  journal={Advances in Neural Information Processing Systems},
  volume={31},
  year={2018}
}

@article{dhariwal2021diffusion,
  title={Diffusion models beat gans on image synthesis},
  author={Dhariwal, Prafulla and Nichol, Alexander},
  journal={Advances in Neural Information Processing Systems},
  volume={34},
  pages={8780--8794},
  year={2021}
}

@article{karras2022elucidating,
  title={Elucidating the design space of diffusion-based generative models},
  author={Karras, Tero and Aittala, Miika and Aila, Timo and Laine, Samuli},
  journal={Advances in Neural Information Processing Systems},
  volume={35},
  pages={26565--26577},
  year={2022}
}

@inproceedings{
song2021denoising,
title={Denoising Diffusion Implicit Models},
author={Jiaming Song and Chenlin Meng and Stefano Ermon},
booktitle={International Conference on Learning Representations},
year={2021},
}

@inproceedings{choi2022perception,
  title={Perception prioritized training of diffusion models},
  author={Choi, Jooyoung and Lee, Jungbeom and Shin, Chaehun and Kim, Sungwon and Kim, Hyunwoo and Yoon, Sungroh},
  booktitle={Proceedings of the IEEE/CVF Conference on Computer Vision and Pattern Recognition},
  pages={11472--11481},
  year={2022}
}

@article{gu2021efficiently,
  title={Efficiently modeling long sequences with structured state spaces},
  author={Gu, Albert and Goel, Karan and R{\'e}, Christopher},
  journal={arXiv preprint arXiv:2111.00396},
  year={2021}
}

@article{liu2024vmamba,
  title={Vmamba: Visual state space model},
  author={Liu, Yue and Tian, Yunjie and Zhao, Yuzhong and Yu, Hongtian and Xie, Lingxi and Wang, Yaowei and Ye, Qixiang and Jiao, Jianbin and Liu, Yunfan},
  journal={Advances in Neural Information Processing Systems},
  volume={37},
  pages={103031--103063},
  year={2024}
}

@misc{huang2024localmambavisualstatespace,
      title={LocalMamba: Visual State Space Model with Windowed Selective Scan}, 
      author={Tao Huang and Xiaohuan Pei and Shan You and Fei Wang and Chen Qian and Chang Xu},
      year={2024},
      eprint={2403.09338},
      archivePrefix={arXiv},
      primaryClass={cs.CV},
      url={https://arxiv.org/abs/2403.09338}, 
}

@article{fedus2022switch,
  title={Switch transformers: Scaling to trillion parameter models with simple and efficient sparsity},
  author={Fedus, William and Zoph, Barret and Shazeer, Noam},
  journal={Journal of Machine Learning Research},
  volume={23},
  number={120},
  pages={1--39},
  year={2022}
}

@article{graves2016adaptive,
  title={Adaptive computation time for recurrent neural networks},
  author={Graves, Alex},
  journal={arXiv preprint arXiv:1603.08983},
  year={2016}
}

@article{balaji2022ediff,
  title={ediff-i: Text-to-image diffusion models with an ensemble of expert denoisers},
  author={Balaji, Yogesh and Nah, Seungjun and Huang, Xun and Vahdat, Arash and Song, Jiaming and Zhang, Qinsheng and Kreis, Karsten and Aittala, Miika and Aila, Timo and Laine, Samuli and others},
  journal={arXiv preprint arXiv:2211.01324},
  year={2022}
}

@article{riquelme2021scaling,
  title={Scaling vision with sparse mixture of experts},
  author={Riquelme, Carlos and Puigcerver, Joan and Mustafa, Basil and Neumann, Maxim and Jenatton, Rodolphe and Susano Pinto, Andr{\'e} and Keysers, Daniel and Houlsby, Neil},
  journal={Advances in Neural Information Processing Systems},
  volume={34},
  pages={8583--8595},
  year={2021}
}

@article{nash2021generating,
  title={Generating images with sparse representations},
  author={Nash, Charlie and Menick, Jacob and Dieleman, Sander and Battaglia, Peter W},
  journal={arXiv preprint arXiv:2103.03841},
  year={2021}
}

@article{saharia2022image,
  title={Image super-resolution via iterative refinement},
  author={Saharia, Chitwan and Ho, Jonathan and Chan, William and Salimans, Tim and Fleet, David J and Norouzi, Mohammad},
  journal={IEEE Transactions on Pattern Analysis and Machine Intelligence},
  volume={45},
  number={4},
  pages={4713--4726},
  year={2023},
  publisher={IEEE}
}

@article{bengio2013estimating,
  title={Estimating or propagating gradients through stochastic neurons for conditional computation},
  author={Bengio, Yoshua and L{\'e}onard, Nicholas and Courville, Aaron},
  journal={arXiv preprint arXiv:1308.3432},
  year={2013}
}

@article{chen2023pixart,
  title={Pixart-$\alpha$: Fast training of diffusion transformer for photorealistic text-to-image synthesis},
  author={Chen, Junsong and Yu, Jincheng and Ge, Chongjian and Yao, Lewei and Xie, Enze and Wu, Yue and Wang, Zhongdao and Kwok, James and Luo, Ping and Lu, Huchuan and others},
  journal={arXiv preprint arXiv:2310.00426},
  year={2023}
}

@article{lu2024fit,
  title={Fit: Flexible vision transformer for diffusion model},
  author={Lu, Zeyu and Wang, Zidong and Huang, Di and Wu, Chengyue and Liu, Xihui and Ouyang, Wanli and Bai, Lei},
  journal={arXiv preprint arXiv:2402.12376},
  year={2024}
}

@inproceedings{gupta2024photorealistic,
  title={Photorealistic video generation with diffusion models},
  author={Gupta, Agrim and Yu, Lijun and Sohn, Kihyuk and Gu, Xiuye and Hahn, Meera and Li, Fei-Fei and Essa, Irfan and Jiang, Lu and Lezama, Jos{\'e}},
  booktitle={European Conference on Computer Vision},
  pages={393--411},
  year={2024},
  organization={Springer}
}

@inproceedings{chen2024gentron,
  title={Gentron: Diffusion transformers for image and video generation},
  author={Chen, Shoufa and Xu, Mengmeng and Ren, Jiawei and Cong, Yuren and He, Sen and Xie, Yanping and Sinha, Animesh and Luo, Ping and Xiang, Tao and Perez-Rua, Juan-Manuel},
  booktitle={Proceedings of the IEEE/CVF Conference on Computer Vision and Pattern Recognition},
  pages={6441--6451},
  year={2024}
}

@article{choromanski2020rethinking,
  title={Rethinking attention with performers},
  author={Choromanski, Krzysztof and Likhosherstov, Valerii and Dohan, David and Song, Xingyou and Gane, Andreea and Sarlos, Tamas and Hawkins, Peter and Davis, Jared and Mohiuddin, Afroz and Kaiser, Lukasz and others},
  journal={arXiv preprint arXiv:2009.14794},
  year={2020}
}

@article{dao2022flashattention,
  title={Flashattention: Fast and memory-efficient exact attention with io-awareness},
  author={Dao, Tri and Fu, Dan and Ermon, Stefano and Rudra, Atri and R{\'e}, Christopher},
  journal={Advances in Neural Information Processing Systems},
  volume={35},
  pages={16344--16359},
  year={2022}
}

@article{stein2023exposing,
  title={Exposing flaws of generative model evaluation metrics and their unfair treatment of diffusion models},
  author={Stein, George and Cresswell, Jesse and Hosseinzadeh, Rasa and Sui, Yi and Ross, Brendan and Villecroze, Valentin and Liu, Zhaoyan and Caterini, Anthony L and Taylor, Eric and Loaiza-Ganem, Gabriel},
  journal={Advances in Neural Information Processing Systems},
  volume={36},
  pages={3732--3784},
  year={2023}
}

@inproceedings{salimansprogressive,
  title={Progressive Distillation for Fast Sampling of Diffusion Models},
  author={Salimans, Tim and Ho, Jonathan},
  booktitle={International Conference on Learning Representations},
  year={2022}
}

@article{song2023consistency,
  title={Consistency Models},
  author={Song, Yang and Dhariwal, Prafulla and Chen, Mark and Sutskever, Ilya},
  journal={arXiv preprint arXiv:2303.01469},
  year={2023},
}

@inproceedings{zhang2023adding,
  title={Adding conditional control to text-to-image diffusion models},
  author={Zhang, Lvmin and Rao, Anyi and Agrawala, Maneesh},
  booktitle={Proceedings of the IEEE/CVF International Conference on Computer Vision},
  pages={3836--3847},
  year={2023}
}

@article{kolesnikov2022uvim,
  title={Uvim: A unified modeling approach for vision with learned guiding codes},
  author={Kolesnikov, Alexander and Susano Pinto, Andr{\'e} and Beyer, Lucas and Zhai, Xiaohua and Harmsen, Jeremiah and Houlsby, Neil},
  journal={Advances in Neural Information Processing Systems},
  volume={35},
  pages={26295--26308},
  year={2022}
}

@inproceedings{pei2025efficientvmamba,
  title={Efficientvmamba: Atrous selective scan for light weight visual mamba},
  author={Pei, Xiaohuan and Huang, Tao and Xu, Chang},
  booktitle={Proceedings of the AAAI Conference on Artificial Intelligence},
  volume={39},
  number={6},
  pages={6443--6451},
  year={2025}
}

@article{yang2024plainmamba,
  title={Plainmamba: Improving non-hierarchical mamba in visual recognition},
  author={Yang, Chenhongyi and Chen, Zehui and Espinosa, Miguel and Ericsson, Linus and Wang, Zhenyu and Liu, Jiaming and Crowley, Elliot J},
  journal={arXiv preprint arXiv:2403.17695},
  year={2024}
}

@inproceedings{esser2024scaling,
  title={Scaling rectified flow transformers for high-resolution image synthesis},
  author={Esser, Patrick and Kulal, Sumith and Blattmann, Andreas and Entezari, Rahim and M{\"u}ller, Jonas and Saini, Harry and Levi, Yam and Lorenz, Dominik and Sauer, Axel and Boesel, Frederic and others},
  booktitle={International Conference on Machine Learning},
  year={2024}
}

@article{teng2024dim,
  title={Dim: Diffusion mamba for efficient high-resolution image synthesis},
  author={Teng, Yao and Wu, Yue and Shi, Han and Ning, Xuefei and Dai, Guohao and Wang, Yu and Li, Zhenguo and Liu, Xihui},
  journal={arXiv preprint arXiv:2405.14224},
  year={2024}
}

@inproceedings{yan2024diffusion,
  title={Diffusion models without attention},
  author={Yan, Jing Nathan and Gu, Jiatao and Rush, Alexander M},
  booktitle={Proceedings of the IEEE/CVF Conference on Computer Vision and Pattern Recognition},
  pages={8239--8249},
  year={2024}
}

@inproceedings{NEURIPS2021_20568692,
 author = {Dai, Zihang and Liu, Hanxiao and Le, Quoc V and Tan, Mingxing},
 booktitle = {Advances in Neural Information Processing Systems},
 editor = {M. Ranzato and A. Beygelzimer and Y. Dauphin and P.S. Liang and J. Wortman Vaughan},
 pages = {3965--3977},
 publisher = {Curran Associates, Inc.},
 title = {CoAtNet: Marrying Convolution and Attention for All Data Sizes},
 url = {https://proceedings.neurips.cc/paper_files/paper/2021/file/20568692db622456cc42a2e853ca21f8-Paper.pdf},
 volume = {34},
 year = {2021}
}

@inproceedings{ma2024sit,
  title={Sit: Exploring flow and diffusion-based generative models with scalable interpolant transformers},
  author={Ma, Nanye and Goldstein, Mark and Albergo, Michael S and Boffi, Nicholas M and Vanden-Eijnden, Eric and Xie, Saining},
  booktitle={European Conference on Computer Vision},
  pages={23--40},
  year={2024},
  organization={Springer}
}

@inproceedings{wang2025parallel,
  title={Parallel sequence modeling via generalized spatial propagation network},
  author={Wang, Hongjun and Byeon, Wonmin and Xu, Jiarui and Gu, Jinwei and Cheung, Ka Chun and Wang, Xiaolong and Han, Kai and Kautz, Jan and Liu, Sifei},
  booktitle={Proceedings of the IEEE/CVF Conference on Computer Vision and Pattern Recognition},
  pages={4473--4483},
  year={2025},
  organization={IEEE}
}

@inproceedings{ergasti2025u,
  title={U-shape mamba: State space model for faster diffusion},
  author={Ergasti, Alex and Botti, Filippo and Fontanini, Tomaso and Ferrari, Claudio and Bertozzi, Massimo and Prati, Andrea},
  booktitle={2025 IEEE/CVF Conference on Computer Vision and Pattern Recognition Workshops},
  pages={3242--3249},
  year={2025},
  organization={IEEE}
}

@inproceedings{
huang2025stochastic,
title={Stochastic Layer-Wise Shuffle for Improving Vision Mamba Training},
author={Zizheng Huang and Haoxing Chen and Jiaqi Li and Jun Lan and Huijia Zhu and Weiqiang Wang and Limin Wang},
booktitle={International Conference on Machine Learning},
year={2025},
url={https://openreview.net/forum?id=6vP20U55bA}
}

\newpage

\appendix

\section{Technical appendices and supplementary material}

\subsection{Implementation Details}
\label{app:details}
We provide specific training details of MoH in Table~\ref{tab:impl}.
\paragraph{Detailed Training Setup.}
We employ mixed-precision training with both AMP-FP16 and AMP-BF16.
All ablation studies are conducted using AMP-FP16 for fair comparison,
while final models are trained with AMP-BF16 for improved stability and performance.
We verify that relative improvements are consistent across both settings.
We use an exponential moving average (EMA) of parameters with decay 0.9999,
and report results using the EMA model.
For CelebA-HQ, we use a batch size of 16 per GPU (4 A6000 GPUs, total batch size 64).
For MS-COCO, we use a batch size of 64 per GPU (4 A100 GPUs, total batch size 256).

\begin{table}[h]
\centering
\footnotesize
\setlength{\tabcolsep}{4pt}
\renewcommand{\arraystretch}{1.15}

\caption{Implementation details of MoH-B.}
\label{tab:impl}

\begin{tabularx}{\columnwidth}{
@{}
>{\raggedright\arraybackslash}p{0.28\columnwidth}
>{\raggedright\arraybackslash}X
@{}
}
\toprule
\textbf{Category} & \textbf{Configuration} \\
\midrule

\textbf{Input}
& Latent size $32\times32$, channels 4, image resolution 256 \\

\textbf{Patch}
& patch size 1 \\

\textbf{Learning Rate}
& 0.0001 \\

\textbf{Hierarchy}
& Encoder stages $\{32,16,8\}$ \\

\textbf{Stage Depth}
& High-res 4, hierarchy 3, bottleneck 4 \\

\textbf{Routing (SSR)}
& Adaptive-$k$ stage routing over $\{32,16,8\}$; threshold 0.5, min stages 2, max stages 3; batch balancing enabled \\

\textbf{Dynamic Bottleneck}
& Enabled; candidates $\{32,16,8\}$; decoder starts from the lowest selected resolution \\

\textbf{Routing (CMR)}
& Top-1 compression routing at output stages $\{16,8\}$; choices are premix depths $\{weak : 0, base : 1, strong : 2\}$ before stride-2 downsampling \\

\textbf{Routing (EDR)}
& Top-1 encoder-depth routing at stages $\{32,16,8\}$; choices are shallow/base/deep depths: $32:\{3,4,5\}$, $16:\{2,3,4\}$, $8:\{3,4,5\}$ \\

\textbf{Training Batch}
& Batch 64 $(16 \times 4)$ for CelebA-HQ $256\times256$ and Batch 256 $(64 \times 4)$ for MS-COCO $256\times256$ \\

\textbf{Mamba}
& Scan type v2; EDR uses shared-prefix depth routing \\

\bottomrule
\end{tabularx}
\end{table}

\subsection{Model size specification}
\label{app:detail_size}

Table~\ref{tab:model_configs} summarizes the model scales used for comparison.
On CelebA-HQ, MoH-S and MoH-B contain 57M and 129M parameters, respectively, while ZigMa contains 133M parameters.
For text-conditioned MS-COCO generation, both ZigMa and MoH additionally employ cross-attention modules for text conditioning, resulting in larger parameter counts even under the same backbone scale.
Accordingly, MoH-S and MoH-B contain 162M and 237M parameters on MS-COCO, compared with 214M for ZigMa.

\begin{table}[h]
\centering
\caption{Model size comparison on CelebA-HQ and MS-COCO $256\times256$.}
\label{tab:model_configs}
\begin{tabular}{lcccc}
\toprule
Dataset & Model & Params (M) & FID$^{5k}$ $\downarrow$\\
\midrule
\multirow{3}{*}{CelebA-HQ $256\times256$}
& ZigMa  & 133 & 14.27 \\
& MoH-S & 57 & 9.16 \\
& MoH-B  & 129 & 7.99 \\
\midrule
\multirow{3}{*}{MS-COCO $256\times256$}
& ZigMa & 214 & 41.80\\
& MoH-S  & 162 & 22.32\\
& MoH-B   & 237 & 20.00\\
\bottomrule
\end{tabular}
\end{table}

\FloatBarrier

\subsection{Sampling and Evaluation Details}
\label{app:sampling_evaluation}

We use the adaptive Dormand--Prince (Dopri5) solver for sampling with
$\mathrm{atol}=10^{-6}$ and $\mathrm{rtol}=10^{-3}$.
The initial latent is sampled from a standard Gaussian distribution with
shape $4\times32\times32$, and evaluation is performed using EMA model
parameters.
For MS-COCO, classifier-free guidance is not used ($\mathrm{CFG}=1.0$).

During online FID validation, we request 50 output time points from the
ODE solver, while 250 output time points are used for offline sampling.
Since Dopri5 uses adaptive integration, these values specify the sampled
output trajectory rather than a fixed number of solver steps.

\FloatBarrier

\subsection{Routing Coordination Analysis and Routing Behavior}
\label{app:routing_coordination}

\begin{table}[H]
\centering
\caption{Timestep-wise CMR routing distributions (\%).}
\label{tab:cmr_timestep}
\begin{tabular}{@{}c ccc ccc ccc@{}}
\toprule
\multirow{2}{*}{Timestep}
& \multicolumn{3}{c}{CMR-only}
& \multicolumn{3}{c}{\makecell{CMR+EDR\\w/o IRC}}
& \multicolumn{3}{c}{\makecell{CMR+EDR\\with IRC}} \\
\cmidrule(lr){2-4}
\cmidrule(lr){5-7}
\cmidrule(lr){8-10}
& weak & base & strong
& weak & base & strong
& weak & base & strong \\
\midrule
0.05 & 50.0 & 0.0  & 50.0 & 50.0 & 50.0 & 0.0  & 0.0   & 51.6 & 48.4 \\
0.15 & 0.0  & 50.0 & 50.0 & 61.0 & 38.6 & 0.4  & 5.3   & 39.8 & 54.9 \\
0.25 & 0.0  & 50.0 & 50.0 & 39.7 & 50.5 & 9.8  & 53.0  & 7.0  & 39.9 \\
0.35 & 41.9 & 50.0 & 8.1  & 1.3  & 48.7 & 50.0 & 89.2  & 1.4  & 9.5  \\
0.45 & 50.0 & 47.0 & 3.0  & 0.0  & 50.0 & 50.0 & 96.1  & 0.2  & 3.7  \\
0.55 & 58.4 & 0.0  & 41.6 & 0.0  & 50.0 & 50.0 & 98.5  & 0.0  & 1.5  \\
0.65 & 77.1 & 0.0  & 22.9 & 47.9 & 2.1  & 50.0 & 99.3  & 0.0  & 0.7  \\
0.75 & 96.3 & 0.0  & 3.7  & 49.8 & 0.2  & 50.0 & 99.4  & 0.0  & 0.6  \\
0.85 & 100.0& 0.0  & 0.0  & 50.0 & 0.0  & 50.0 & 100.0 & 0.0  & 0.0  \\
0.95 & 100.0& 0.0  & 0.0  & 50.0 & 0.0  & 50.0 & 100.0 & 0.0  & 0.0  \\
\bottomrule
\end{tabular}
\end{table}

\begin{table}[h]
\centering
\caption{Timestep-wise EDR routing distributions (\%).}
\label{tab:edr_timestep}
\begin{tabular}{@{}c ccc ccc ccc@{}}
\toprule
\multirow{2}{*}{Timestep}
& \multicolumn{3}{c}{EDR-only}
& \multicolumn{3}{c}{\makecell{CMR+EDR\\w/o IRC}}
& \multicolumn{3}{c}{\makecell{CMR+EDR\\with IRC}} \\
\cmidrule(lr){2-4}
\cmidrule(lr){5-7}
\cmidrule(lr){8-10}
& shallow & base & deep
& shallow & base & deep
& shallow & base & deep \\
\midrule
0.05 & 0.0   & 33.3 & 66.7 & 0.0   & 0.0   & 100.0 & 33.3 & 1.4  & 65.4 \\
0.15 & 0.0   & 33.3 & 66.7 & 0.0   & 0.0   & 100.0 & 34.8 & 51.1 & 14.1 \\
0.25 & 33.3  & 66.7 & 0.0  & 0.0   & 0.0   & 100.0 & 36.3 & 62.0 & 1.7  \\
0.35 & 33.3  & 66.7 & 0.0  & 0.0   & 66.7  & 33.3  & 34.0 & 65.7 & 0.3  \\
0.45 & 66.7  & 33.3 & 0.0  & 0.0   & 66.7  & 33.3  & 27.9 & 71.9 & 0.2  \\
0.55 & 100.0 & 0.0  & 0.0  & 0.0   & 100.0 & 0.0   & 22.9 & 77.0 & 0.1  \\
0.65 & 100.0 & 0.0  & 0.0  & 33.3  & 33.3  & 33.3  & 11.3 & 88.4 & 0.3  \\
0.75 & 100.0 & 0.0  & 0.0  & 33.3  & 33.3  & 33.3  & 0.6  & 95.2 & 4.2  \\
0.85 & 100.0 & 0.0  & 0.0  & 100.0 & 0.0   & 0.0   & 0.0  & 99.2 & 0.8  \\
0.95 & 100.0 & 0.0  & 0.0  & 100.0 & 0.0   & 0.0   & 0.7  & 99.2 & 0.2  \\
\bottomrule
\end{tabular}
\end{table}

\begin{table}[t]
\centering
\caption{Conditional EDR routing distributions under CMR decisions, comparing models with and without IRC.}
\label{tab:conditional_cmr_edr}
\begin{tabular}{@{}c l l c@{}}
\toprule
\makecell{Timestep\\range}
& Model
& CMR decision
& \makecell{EDR decision\\(shallow / base / deep)} \\
\midrule

\multirow{6}{*}{\makecell{Early\\(0.00--0.33)}}
& \multirow{3}{*}{w/o IRC}
& weak ($n=1545$, 50.3\%)   & 0.0\% / 0.0\% / 100.0\% \\
& & base ($n=1424$, 46.4\%) & 0.0\% / 0.0\% / 100.0\% \\
& & strong ($n=103$, 3.4\%) & 0.0\% / 0.0\% / 100.0\% \\
\cmidrule(lr){2-4}
& \multirow{3}{*}{with IRC}
& weak ($n=597$, 19.4\%)    & 24.8\% / 74.5\% / 0.7\% \\
& & base ($n=1008$, 32.8\%) & 12.4\% / 33.3\% / 54.3\% \\
& & strong ($n=1467$, 47.8\%) & 38.7\% / 14.0\% / 47.3\% \\
\midrule

\multirow{6}{*}{\makecell{Mid\\(0.34--0.66)}}
& \multirow{3}{*}{w/o IRC}
& weak ($n=504$, 12.3\%)    & 0.0\% / 0.0\% / 100.0\% \\
& & base ($n=1544$, 37.7\%) & 0.0\% / 33.2\% / 66.8\% \\
& & strong ($n=2048$, 50.0\%) & 0.0\% / 100.0\% / 0.0\% \\
\cmidrule(lr){2-4}
& \multirow{3}{*}{with IRC}
& weak ($n=3923$, 95.8\%)   & 33.2\% / 66.5\% / 0.3\% \\
& & base ($n=16$, 0.4\%)    & 12.5\% / 87.5\% / 0.0\% \\
& & strong ($n=157$, 3.8\%) & 99.4\% / 0.6\% / 0.0\% \\
\midrule

\multirow{6}{*}{\makecell{Late\\(0.67--1.00)}}
& \multirow{3}{*}{w/o IRC}
& weak ($n=1534$, 49.9\%)   & 66.8\% / 0.0\% / 33.2\% \\
& & base ($n=2$, 0.1\%)     & 0.0\% / 0.0\% / 100.0\% \\
& & strong ($n=1536$, 50.0\%) & 66.7\% / 33.3\% / 0.0\% \\
\cmidrule(lr){2-4}
& \multirow{3}{*}{with IRC}
& weak ($n=3066$, 99.8\%)   & 0.6\% / 97.0\% / 2.4\% \\
& & base ($n=0$, 0.0\%)     & -- / -- / -- \\
& & strong ($n=6$, 0.2\%)   & 16.7\% / 16.7\% / 66.7\% \\
\bottomrule

\end{tabular}
\end{table}

\FloatBarrier

\paragraph{Analysis of Router Coordination.}
Tables~\ref{tab:cmr_timestep}--\ref{tab:conditional_cmr_edr}
further illustrate how IRC coordinates CMR and EDR throughout the
denoising trajectory.
CMR and EDR control distinct but interdependent aspects of the same
hierarchical computation path.
CMR determines the spatial configuration presented to the subsequent
Mamba blocks by controlling feature mixing and compression, whereas EDR
determines how deeply information is propagated under that spatial
configuration.
Consequently, the appropriate Mamba depth depends not only on the
denoising timestep, but also on the spatial representation produced by CMR.

Without IRC, jointly training CMR and EDR does not naturally establish
this dependency.
The coarse-to-fine CMR policy becomes less structured, while EDR frequently
exhibits saturated depth decisions that are insensitive to the selected
CMR route.
For example, during early denoising, EDR selects the deep route in
100\% of cases regardless of whether CMR selects weak, base, or strong
mixing.
With IRC, the conditional EDR distribution instead changes according to
the spatial configuration selected by CMR.
During the same early interval, weak CMR is predominantly followed by
base EDR (74.5\%), whereas base CMR is more frequently paired with deep
EDR (54.3\%).
This conditional relationship also evolves across the denoising trajectory:
during the mid interval, strong CMR is paired with shallow EDR in 99.4\%
of cases, while during the late interval, weak CMR is paired with base EDR
in 97.0\% of cases.

The marginal routing distributions provide a complementary view of this
behavior.
With IRC, CMR progressively shifts toward weaker spatial processing as
denoising proceeds, selecting the weak route almost exclusively at later
timesteps, while EDR simultaneously adapts its propagation depth to the
resulting spatial context.
Thus, IRC does not simply encourage CMR and EDR to make similar routing
decisions; rather, it coordinates their distinct roles so that Mamba
propagation depth is selected in relation to both the spatial configuration
and the current denoising state.
This behavior is consistent with the coarse-to-fine motivation of MoH:
stronger spatial transformation and context propagation are available when
constructing representations from highly noisy inputs, while later stages
favor lighter spatial processing as fine-grained information emerges.
Consistent with this coordinated behavior, IRC improves FID from 11.00
to 9.51 under the same fixed top-3 SSR setting.

\begin{figure}[h]
\centering
\includegraphics[width=\linewidth]{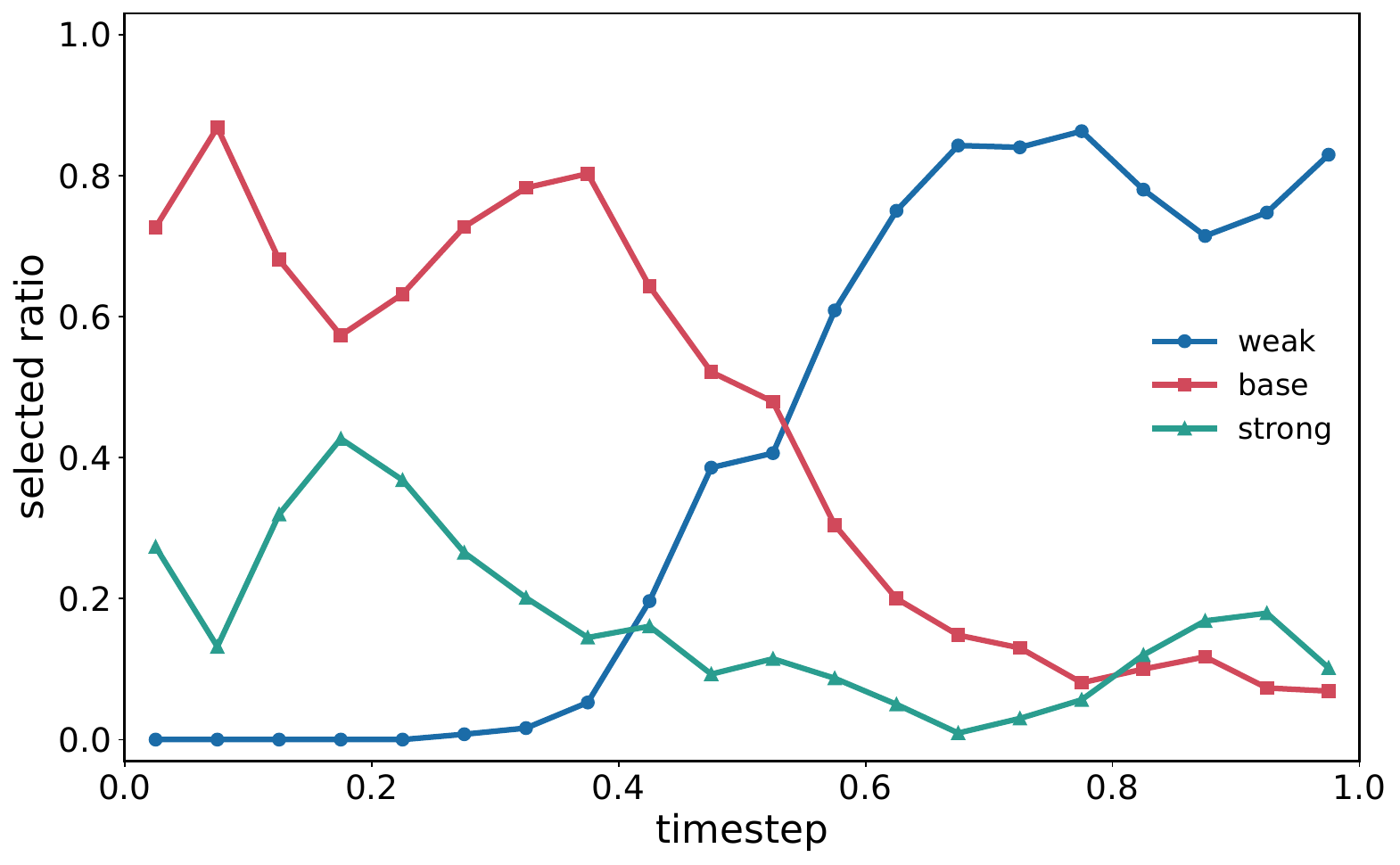}
\caption{CMR behavior at third stage ($8\times8$ resolution).}
\label{fig:cmr8}
\end{figure}

\begin{figure}[h]
\centering
\includegraphics[width=\linewidth]{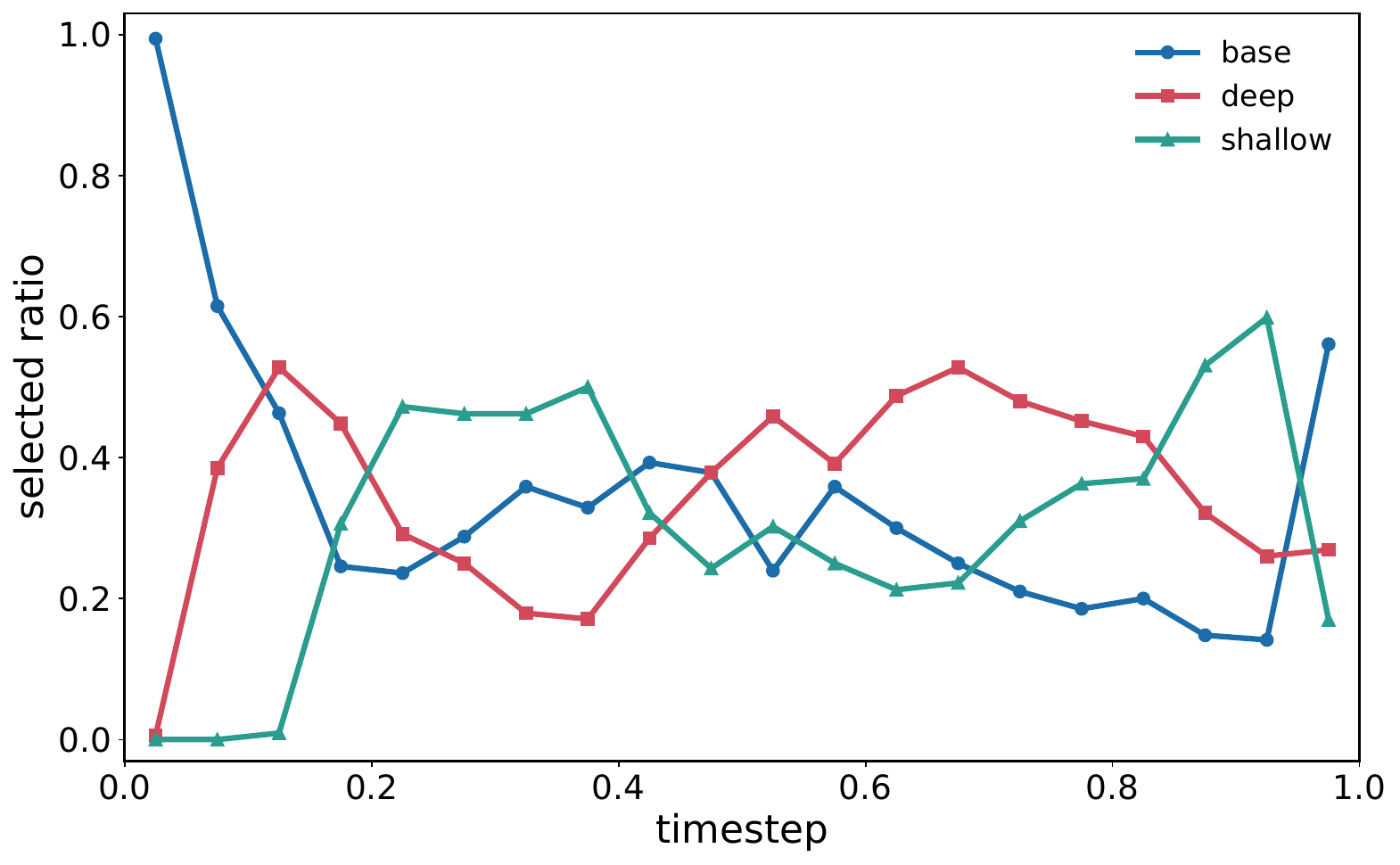}
\caption{EDR behavior at third stage ($8\times8$ resolution).}
\label{fig:edr8}
\end{figure}

\begin{figure}[h]
\centering
\includegraphics[width=\linewidth]{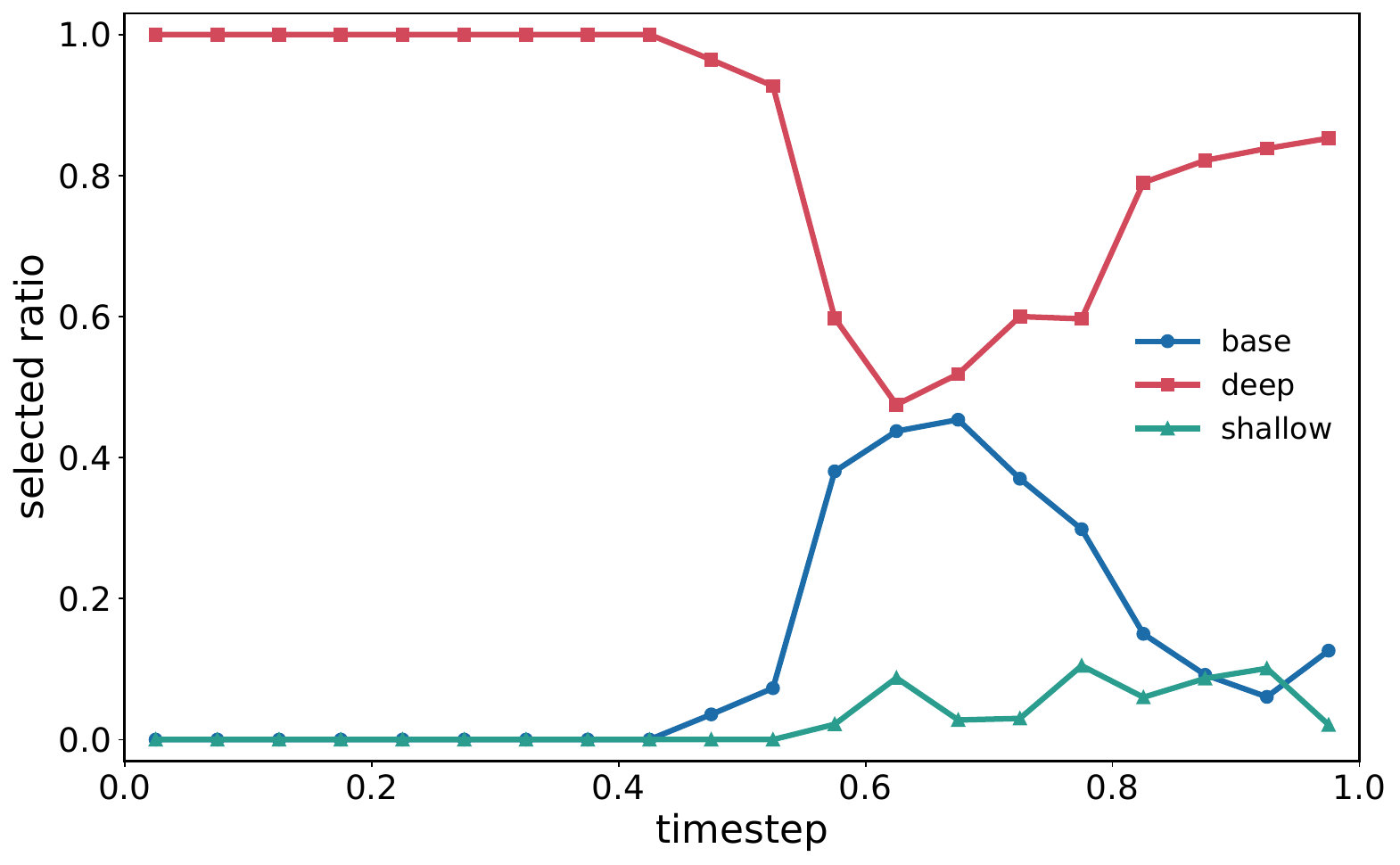}
\caption{EDR behavior at first stage ($32\times32$ resolution).}
\label{fig:edr32}
\end{figure}

\paragraph{Analysis of Routing Behavior across Timesteps and Stages.}
Figures~\ref{fig:cmr8}--\ref{fig:edr32} further visualize how the
routing decisions evolve across denoising timesteps and hierarchical stages.
As shown in Fig.~\ref{fig:cmr8}, CMR exhibits a clear transition in spatial
processing: stronger mixing is preferred during earlier timesteps, whereas
the weak route becomes dominant as denoising progresses.
This suggests that the model allocates more explicit spatial transformation
when constructing representations from noisy inputs and progressively reduces
such processing as finer structures emerge.

EDR exhibits a complementary, stage-dependent behavior.
At the highest-resolution stage (Fig.~\ref{fig:edr32}), deep Mamba processing
dominates the early timesteps and is gradually replaced by lighter propagation
as denoising proceeds.
At the lower-resolution stage (Fig.~\ref{fig:edr8}), the routing distribution
is more diverse across shallow, base, and deep configurations, indicating that
the required propagation depth also depends on the spatial scale at which
Mamba operates.
Thus, EDR does not follow a single depth schedule shared across the hierarchy,
but adapts Mamba propagation jointly to the denoising state and representation
scale.

Finally, Fig.~\ref{fig:ssr} shows that SSR also changes the active
representation levels throughout denoising.
The $32\times32$ stage remains a primary pathway, while the relative use of
the $16\times16$ and $8\times8$ stages varies substantially with timestep,
demonstrating that the model dynamically adjusts its multi-scale representation
rather than relying on a fixed hierarchy.
Taken together, Figs.~\ref{fig:cmr8}--\ref{fig:edr32} show that spatial
mixing, Mamba propagation depth, and active representation scale all evolve
along the denoising trajectory.
These learned routing patterns are consistent with the coarse-to-fine nature
of diffusion: stronger aggregation and propagation are emphasized when
forming structure from noisy representations, while the computation shifts
toward finer and lighter processing as denoising progresses.

\FloatBarrier

\subsection{Training Stability}
\label{app:training_stability}

\begin{figure}[h]
\centering
\includegraphics[width=\linewidth]{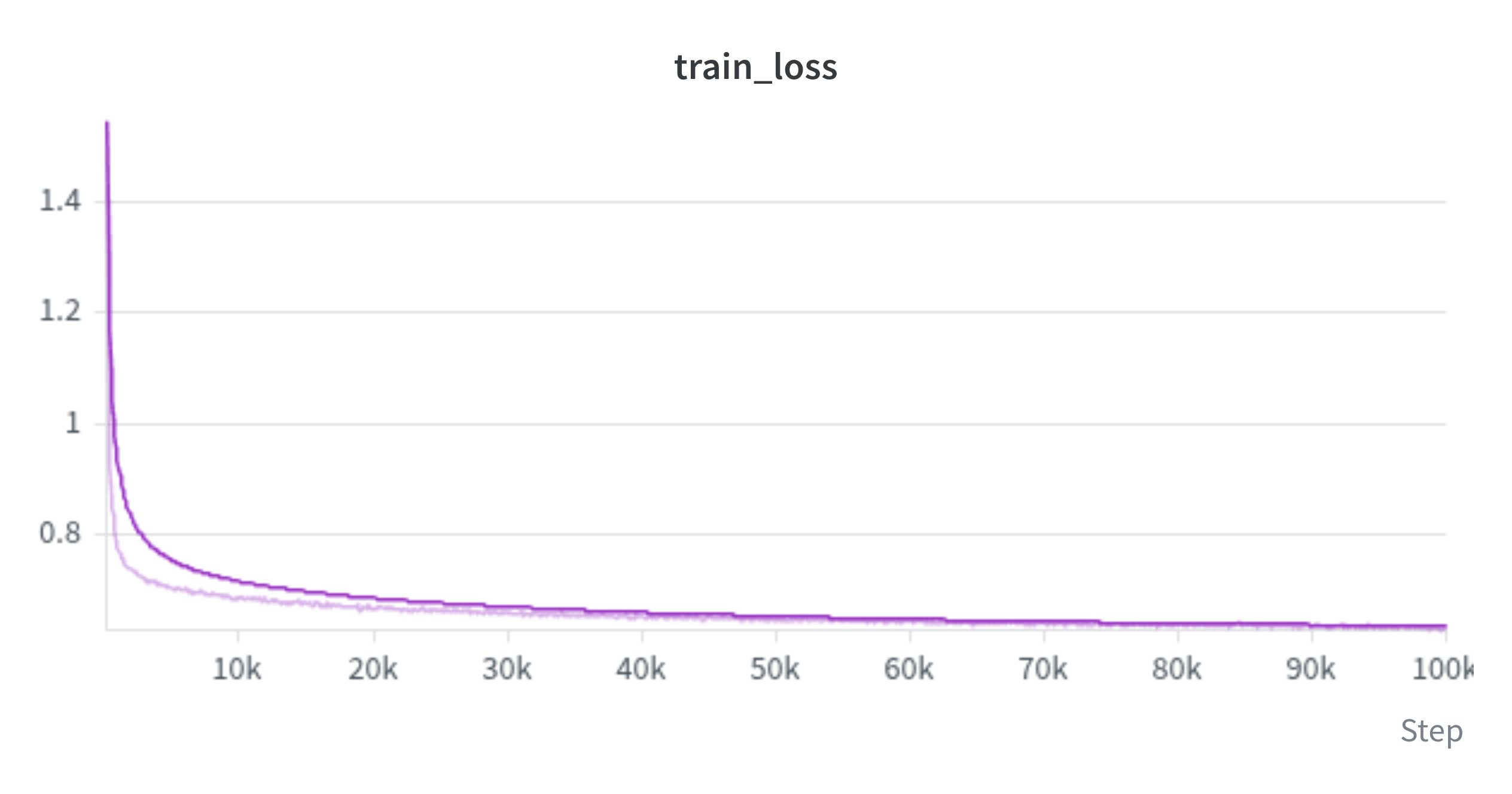}
\caption{Training loss curves of MoH-B on CelebA-HQ $256\times256$.}
\label{fig:celeb_trainloss}
\end{figure}

\begin{figure}[h]
\centering
\includegraphics[width=\linewidth]{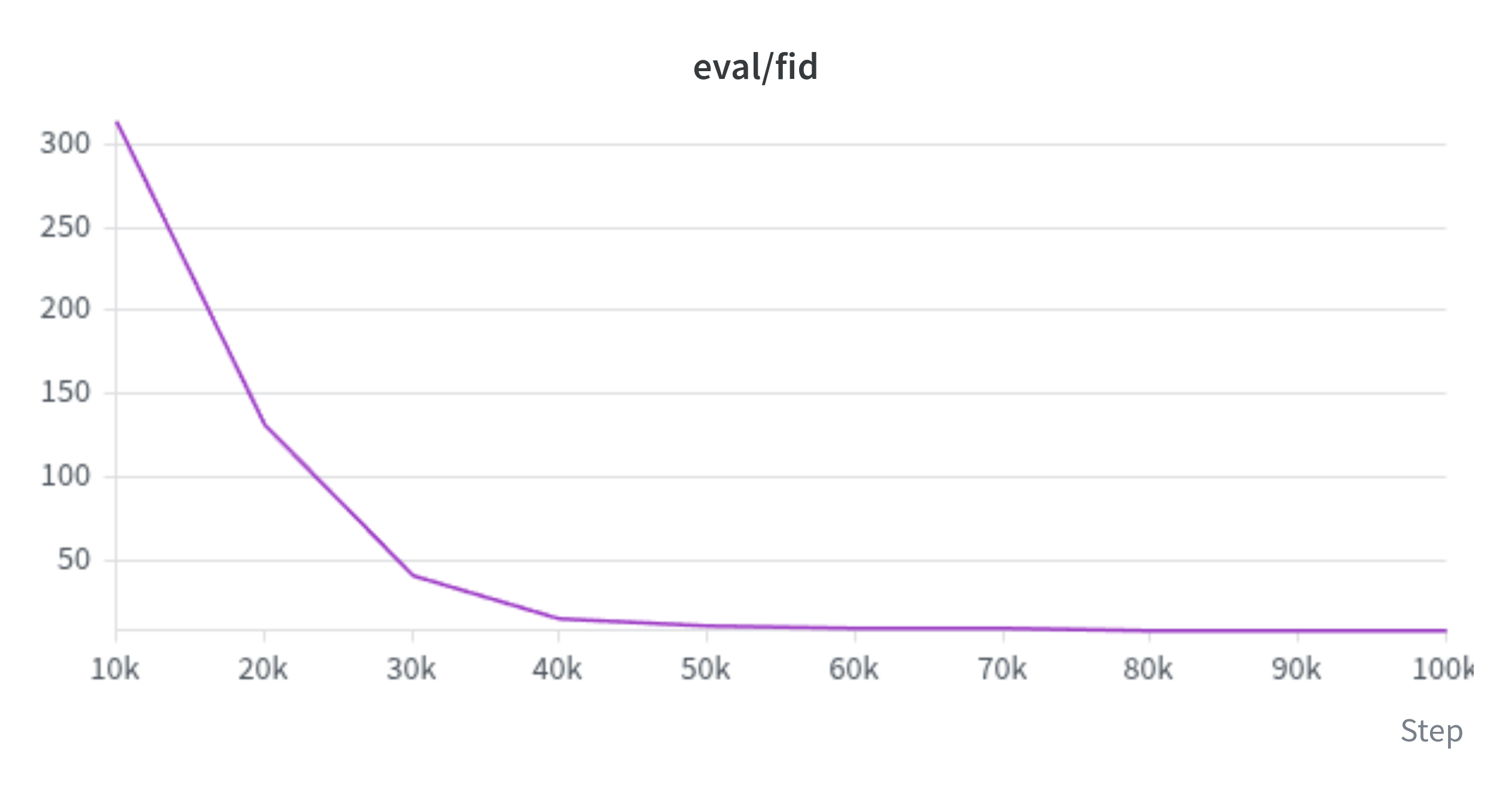}
\caption{FID$^{5k}$ progression of MoH-B on CelebA-HQ $256\times256$.}
\label{fig:celeb_fid}
\end{figure}

As shown in Fig.~\ref{fig:celeb_trainloss} and Fig.~\ref{fig:celeb_fid},
both training loss and FID improve smoothly throughout training, with no
evidence of optimization collapse or late-stage instability.
MoH reaches an FID of 7.99 at 100K steps.
These results indicate that dynamic routing does not hinder convergence.


\paragraph{Router Utilization.}
We further examine whether the learned routers collapse to a small subset of routing choices.
As shown in Table~\ref{tab:router_utilization}, all routing options remain actively utilized.
SSR selects all three stages with non-trivial frequencies, while CMR and EDR also distribute their decisions across all available compression and depth choices at both hierarchical stages.
These results indicate that MoH learns structured routing policies without collapsing to a fixed computation path.

\begin{table}[h]
\centering
\caption{Average router utilization of MoH-B on CelebA-HQ $256\times256$.}
\label{tab:router_utilization}
\begin{tabular}{lccc}
\toprule
Router / Stage & \multicolumn{3}{c}{Selection ratio} \\
\midrule
SSR & $32$: 0.776 & $16$: 0.633 & $8$: 0.591 \\
\midrule
CMR ($16\times16$) & weak: 0.201 & base: 0.216 & strong: 0.583 \\
CMR ($8\times8$)  & weak: 0.261 & base: 0.286 & strong: 0.453 \\
\midrule
EDR ($32\times32$) & shallow: 0.027 & base: 0.125 & deep: 0.848 \\
EDR ($16\times16$) & shallow: 0.195 & base: 0.362 & deep: 0.443 \\
EDR ($8\times8$)  & shallow: 0.324 & base: 0.381 & deep: 0.295 \\
\bottomrule
\end{tabular}
\end{table}

\subsection{Qualitative results}

\begin{figure}[h]
  \centering
  \includegraphics[width=\linewidth]{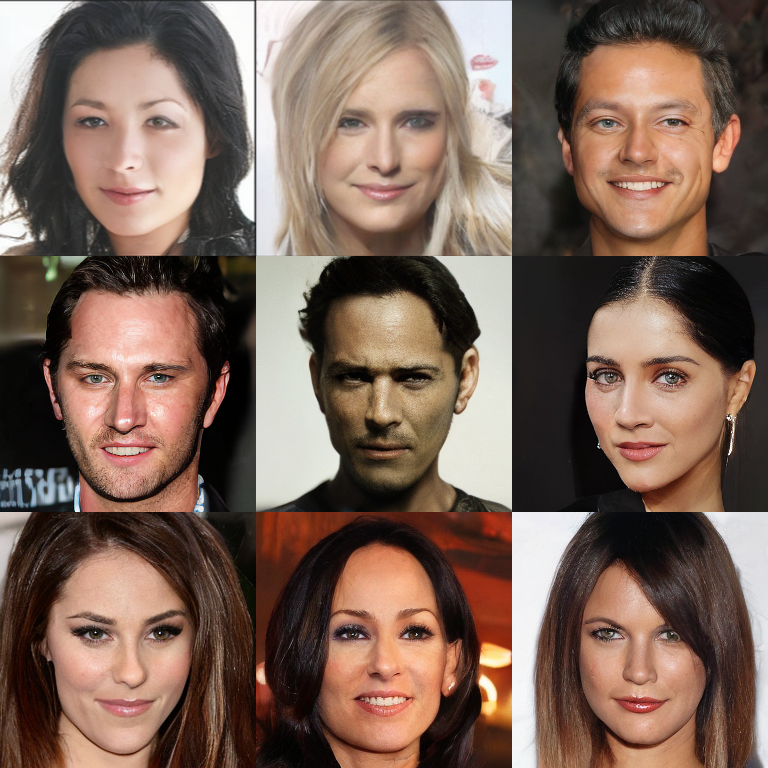}
  \caption{
Visualization of generated samples on CelebA-HQ $256\times256$.
}

  \label{fig:c1}
\end{figure}

\begin{figure}[h]
  \centering
  \includegraphics[width=\linewidth]{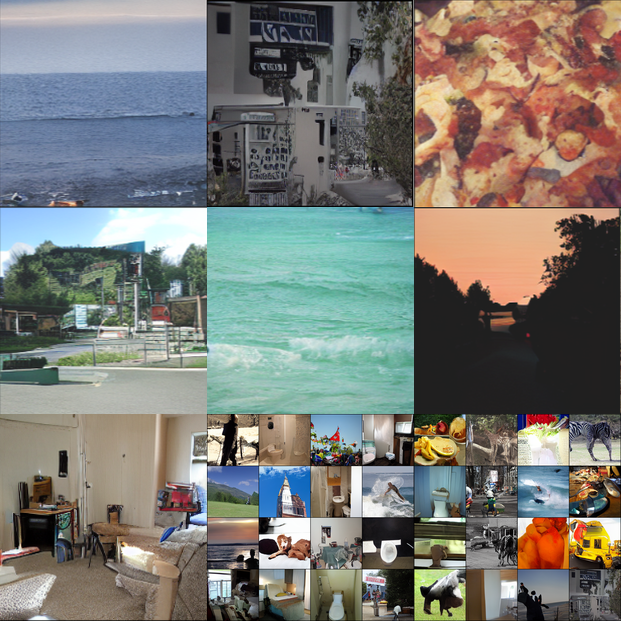}
  \caption{
Visualization of generated samples on MS-COCO $256\times256$.
}

  \label{fig:c2}
\end{figure}

Fig.~\ref{fig:c1} and Fig.~\ref{fig:c2} show generated samples from \textbf{MoH-B} on CelebA-HQ $256\times256$ and MS-COCO $256\times256$.
On CelebA-HQ, MoH-B generates visually coherent facial structures with fine-grained details.
On MS-COCO, the model produces diverse scenes and object compositions, demonstrating its applicability to more complex image distributions.

\FloatBarrier

\section{Limitations}
\label{app:limitation}
Due to limited computational resources, our experiments are primarily conducted
at $256\times256$ resolution and do not cover substantially larger model scales
or higher-resolution generation.
We plan to extend the evaluation to larger-scale and higher-resolution generation in future work.

\section{License note}
\label{app:license}
CelebA-HQ is used for non-commercial research purposes under the applicable dataset usage terms. MS-COCO annotations are distributed under CC BY 4.0, while the images retain their respective Flickr licenses. We use both datasets for research purposes and follow the applicable usage terms.

\FloatBarrier

\end{document}